\documentclass[]{damo}

\usepackage{wrapfig}
\usepackage{tabularx}
\usepackage{textcomp}
\usepackage{stfloats}
\usepackage{url}
\usepackage{verbatim}
\usepackage{graphicx}
\usepackage{titlesec}
\usepackage{tocloft}
\usepackage{adjustbox}
\usepackage{multirow}
\usepackage{pifont}
\usepackage{tikz}
\usepackage{comment}
\usepackage{amsmath,amssymb} 
\usepackage{colortbl}  
\usepackage{color}
\usepackage{booktabs} 
\usepackage{hyperref}
\usepackage{graphicx}    
\usepackage{subcaption} 
\usepackage{booktabs}
\usepackage{amsmath} 
\usepackage{multirow} 
\usepackage{booktabs} 
\usepackage{subcaption} 
\RequirePackage{xspace}

\usepackage{times}
\usepackage[table]{xcolor}
\usepackage{enumitem}
\usepackage{bbm}
\newcommand{\method}{StateWAM}

\newcommand{\ptitle}[1]{\noindent\textbf{#1}\hspace{5pt}}
\definecolor{oursblue}{RGB}{46,101,163}

\makeatletter
\DeclareRobustCommand\onedot{\futurelet\@let@token\@onedot}
\def\@onedot{\ifx\@let@token.\else.\null\fi\xspace}

\makeatother

\usepackage{makecell}

\definecolor{adptorange}{RGB}{248, 205, 172}
\definecolor{cmpblue}{RGB}{189, 215, 238}
\definecolor{cmpblue}{RGB}{189, 215, 238}

\definecolor{our_red}{RGB}{232,157,160}
\definecolor{our_blue}{RGB}{136,206,230}
\definecolor{our_orange}{RGB}{246,200,168}
\definecolor{our_green}{RGB}{178,211,164}

\definecolor{attn_code0}{RGB}{247,215,200}
\definecolor{attn_code1}{RGB}{238,169,139}
\definecolor{mlp_code0}{RGB}{204,201,221}
\definecolor{mlp_code1}{RGB}{102,95,153}

\definecolor{token_blue}{RGB}{84, 120, 140}

\definecolor{myMagenta}{rgb}{0.9,0,0.4}

\usepackage{pifont}       
\usepackage{bbding}       
\usepackage{fontawesome}
\usepackage{xspace}

\usepackage{float}

\newlength\savewidth

\newcolumntype{x}[1]{>{\centering\arraybackslash}p{#1pt}}
\newcolumntype{y}[1]{>{\raggedright\arraybackslash}p{#1pt}}
\newcolumntype{z}[1]{>{\raggedleft\arraybackslash}p{#1pt}}

\renewcommand{\paragraph}[1]{\vspace{1mm}\noindent\textbf{#1}}
\usepackage{colortbl}
\usepackage{xcolor}
\usepackage{wrapfig}

\renewcommand{\paragraph}[1]{\vspace{1.25mm}\noindent\textbf{#1}}

\usepackage{algorithm}
\usepackage{listings}

\definecolor{codeblue}{rgb}{0.25, 0.5, 0.5}
\definecolor{codekw}{rgb}{0.35, 0.35, 0.75}
\lstdefinestyle{Pytorch}{
    language = Python,
    backgroundcolor = \color{white},
    basicstyle = \fontsize{9pt}{8pt}\selectfont\ttfamily\bfseries,
    columns = fullflexible,
    aboveskip=1pt,
    belowskip=1pt,
    breaklines = true,
    captionpos = b,
    commentstyle = \color{codeblue},
    keywordstyle = \color{codekw},
}

\definecolor{green}{HTML}{009000}
\definecolor{red}{HTML}{ea4335}
\definecolor{verispaceblue}{HTML}{EDF3FF}

\title{%
  \raisebox{-0.15em}{\includegraphics[height=1.3em]{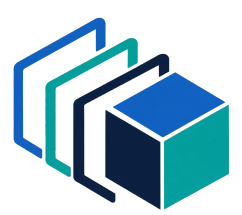}}%
  \hspace{0.18em}StateWAM: Persistent World State for World Action Models%
}

\author[1, 2]{Guiyu Zhao}
\author[1]{Longteng Guo}
\author[1]{Jun Fu}
\author[1, 2]{Bin Cao}
\author[1, 2]{Yanghong Mei}
\author[1, 2]{Junyou Zhu}
\author[1, 2]{Rui Zhao}
\author[1, 2, \dagger]{Jing Liu}

\affiliation[1]{Institute of Automation, Chinese Academy of Sciences\\} 
\affiliation[2]{University of Chinese Academy of Sciences}
\contribution[\dagger]{Corresponding author}

\abstract{
World action models (WAMs) couple future observation prediction with action generation, yet this predictive capability does not by itself maintain a world state across decisions.
Under partial observability, reliable manipulation requires both updating spatial evidence as the scene changes and retaining historical context relevant to task progress.
We introduce \method{}, a framework for world-state-action modeling through complementary \emph{state evolution} and \emph{state retention}.
For state evolution, Geometry-Grounded State Updating lifts visual features into a shared 3D voxel grid, fuses observations across views and time, and revises stale evidence using visibility cues.
For state retention, Local--Global State Recalling preserves compact, proprioception-conditioned snapshots spanning recent and key historical states.
The resulting spatial and temporal state tokens jointly condition video--action generation.
A training-only State-to-World Prediction module directly supervises state representations through current and future multi-view latent alignment, without decoder overhead at inference.
\method{} exceeds X-WAM by up to $24.3$ percentage points under zero-shot all-view blackouts and achieves $68.5\%$ success on real-world long-horizon tasks, a gain of $42.5$ percentage points.
It also attains $74.1\%$ success on RMBench and $93.6\%$ / $93.1\%$ under the Clean/Random settings of RoboTwin~2.0, demonstrating the effectiveness of persistent world-state conditioning across memory-dependent and standard manipulation tasks.
}

\date{\today} 
\code{https://github.com/guiyuzhao/StateWAM}

\begin{document}
\thispagestyle{firstheader}
\maketitle
\pagestyle{empty}

\begin{figure*}[t]
\centering
\includegraphics[width=1.0\textwidth]{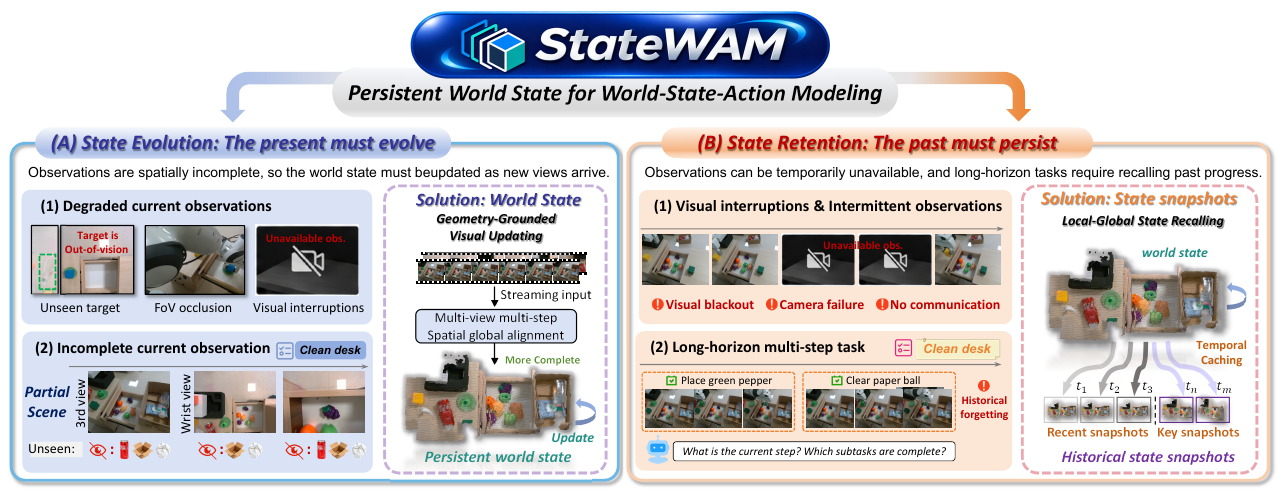}
\vspace{0.5mm}
\caption{\textbf{StateWAM: Stateful world-action modeling through state evolution and retention.}
        \textbf{(A) State Evolution---the present must evolve:}
        Spatially incomplete observations require integrating evidence across
        views and time into a persistent world state.
        Geometry-grounded updating retains previously observed regions and
        revises stale spatial evidence as new observations arrive.
        \textbf{(B) State Retention---the past must persist:}
        Visual interruptions and long-horizon tasks require context beyond
        the latest observation and world state.
        Compact recent and key state snapshots preserve interaction history
        to support subsequent decisions.
        Together, these complementary mechanisms provide persistent world-state
        conditioning for world-action models under partial observability and visual interruptions.}
\label{fig:teaser}
\end{figure*}

\section{Introduction}
\label{sec:introduction}

Vision-language-action models (VLAs) transfer semantic priors from
vision-language models to robot control, while world-action models
(WAMs) extend this paradigm by coupling future observation prediction
with action generation.
However, predicting future observations does not by itself establish
a world state that persists across successive decisions.
When conditioned on transient observations, a WAM must act on
incomplete visual evidence: objects may leave the camera view,
occlusions may hide relevant regions, and visual input may become
temporarily unavailable.
Meanwhile, robot interactions alter the scene, requiring previously
acquired evidence to be continually reconciled with new observations.
These challenges motivate a shift from transient observation
conditioning toward \emph{stateful world-action modeling}, in which
an explicitly maintained world state provides context across decisions.
We therefore ask:
\emph{How can world-action models maintain persistent world states
beyond transient observations?}

The first requirement is \textbf{State Evolution}: maintaining a
spatial world state that incorporates new evidence while remaining
useful beyond the current observation (\cref{fig:teaser}~(A)).
An RGB-D observation captures only visible surfaces, and multiple
cameras provide complementary views that require association within
a shared spatial frame.
Integrating these observations over time allows previously observed
regions to remain available when they leave the field of view or
become occluded.
Persistence, however, cannot mean indiscriminate accumulation.
After an object moves, retaining its old geometry can introduce
conflicting evidence into subsequent decisions.
A useful world state must therefore combine cross-view integration
with selective revision: preserving information that is temporarily
unobserved while updating evidence contradicted by new measurements.
This distinction allows the world state to remain persistent
without treating the environment as static.

The second requirement is \textbf{State Retention}: preserving
historical context that remains relevant after the current world
state changes (\cref{fig:teaser}~(B)).
An up-to-date scene representation need not reveal which interactions
have occurred or which subtasks have already been completed.
For example, an object's former location may be obsolete for
describing the present scene yet remain informative about task progress.
Maintaining only the latest fused state can lose such context,
whereas retaining every historical observation introduces redundancy
and increases the information the policy must process.
Long-horizon manipulation therefore calls for a compact record of
historical states alongside the evolving world state.
These requirements are complementary:
\emph{the present must evolve, while the past must persist}.
Together, they provide both spatial evidence and interaction history
for decisions made under partial or temporarily missing observations.

We present \method{}, a framework for world-state-action modeling
through complementary state evolution and retention
(\cref{fig:teaser}).
\textbf{State Evolution}, implemented through
\emph{Geometry-Grounded State Updating}, lifts visual VAE features
into a shared 3D voxel grid, fuses observations across views and
time, and removes stale spatial evidence through visibility-guided
revision.
A query-based readout produces spatial state tokens.
\textbf{State Retention}, implemented through
\emph{Local--Global State Recalling}, summarizes these tokens
conditioned on proprioception and retains compact snapshots in
recent and key historical buffers, producing temporal state tokens.
To make the maintained states informative for world prediction,
we further introduce \emph{State-to-World Prediction}.
Since joint video--action supervision can exploit visual tokens
without sufficiently constraining the state pathway, this
training-only decoder directly supervises world-state hidden
representations by predicting current and future multi-view
latent features aligned with frozen visual VAE targets.
Both state token streams condition joint video--action generation,
while the auxiliary decoder is removed at inference.

Our experiments evaluate both manipulation performance and the value
of persistent state when current observations are insufficient.
Under zero-shot visual interruptions, \method{} exceeds
X-WAM~\cite{guo2026unified} by up to $24.3$ percentage points during
all-view blackouts, supporting the use of retained world state when
fresh visual evidence is unavailable.
On real-world long-horizon tasks, it achieves $68.5\%$ average success,
surpassing X-WAM by $42.5$ percentage points.
It also achieves $74.1\%$ success on the memory-dependent
RMBench~\cite{chen2026rmbench}, demonstrating effectiveness on tasks
requiring historical context.
Beyond these settings, \method{} attains $93.6\%$ / $93.1\%$ success
under the \emph{Clean} / \emph{Random} settings of
RoboTwin~2.0~\cite{chen2025robotwin}, outperforming the evaluated
VLA and WAM baselines.
Together, these results support persistent world-state conditioning
across standard manipulation, extended interactions, and observation
interruptions.

In summary, our contributions are threefold:
\begin{itemize}[leftmargin=*,nosep]
\item We introduce \method{}, a WAM with persistent world state modeling, extending robust action generation beyond transient observations.
\item We develop complementary mechanisms for state evolution
and retention: geometry-grounded state updating maintains a
revisable spatial state, while local--global state
recalling preserves compact historical states.
\item We develop a unified world-state-action architecture with a state-to-world prediction module that enforces foresight-guided multi-view latent alignment to ground state representations without decoder inference overhead.
\end{itemize}






\begin{figure*}[t]
\centering
\includegraphics[width=1.0\textwidth]{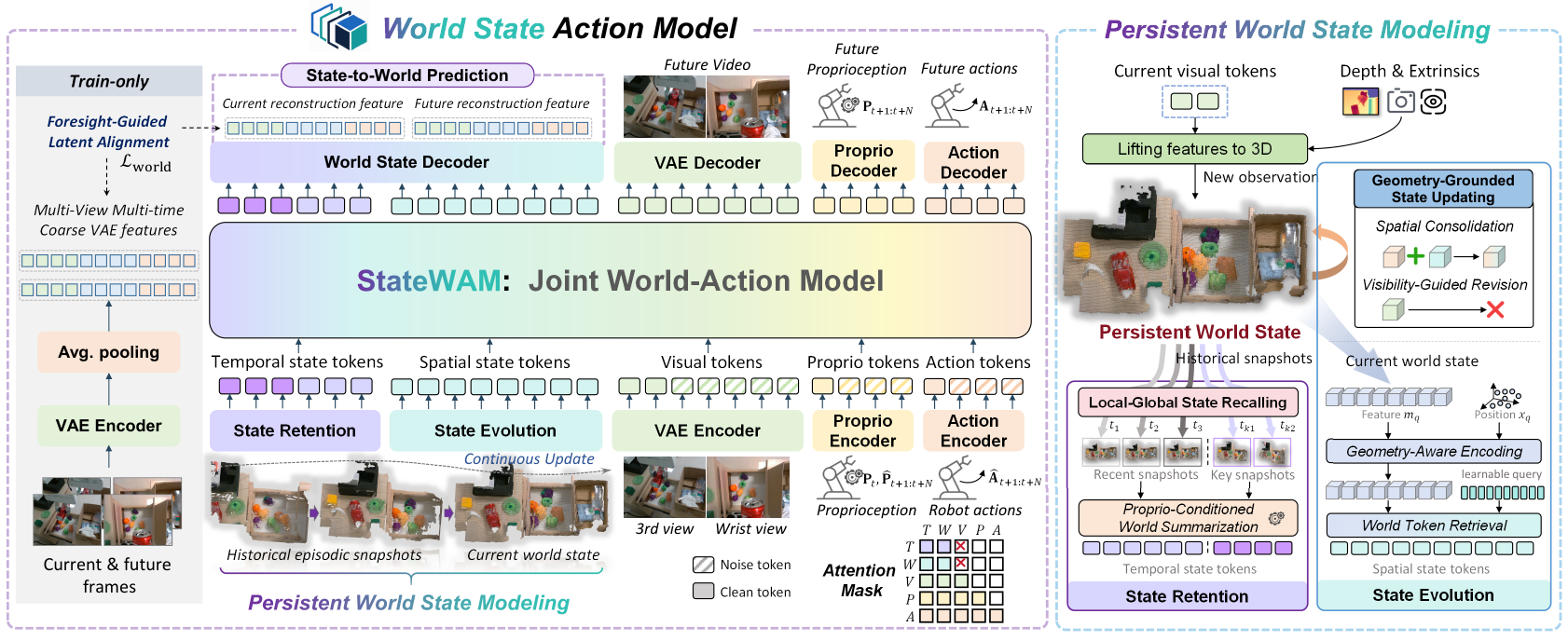}
\vspace{0.5mm}
\caption{\textbf{Architecture of \method{}.} \textbf{Right (Persistent World State Modeling):} \textit{State Evolution} lifts visual tokens into 3D through \textit{Geometry-Grounded State Updating}, consolidating new observations and revising stale evidence. \textit{Geometry-Aware Encoding} and \textit{World Token Retrieval} convert the maintained world state into fixed-budget spatial state tokens $W_t$. \textit{State Retention} combines \textit{Local--Global State Recalling} with \textit{Proprio-Conditioned World Summarization} to encode recent and key historical snapshots as temporal state tokens $T_t$. \textbf{Left (World-State-Action Model):} Temporal ($T_t$) and spatial ($W_t$) state tokens are prepended to visual ($V_t$), proprioceptive ($P_t$), and action ($A_t$) tokens within a joint-attention diffusion transformer. A structured attention mask guides joint denoising of future video, proprioception, and actions. Training-only \textit{State-to-World Prediction} uses a world state decoder and \textit{Foresight-Guided Latent Alignment} to supervise state representations with current and future multi-view coarse VAE features.}
\label{fig:overview}
\end{figure*}
\section{Related Work}
\label{sec}

\ptitle{Vision-Language-Action Models.}
VLA models~\cite{brohan2023rt, kim2024openvla, kim2025fine, black2024pi_0} transfer semantic knowledge from pretrained vision-language models~\cite{karamcheti2024prismatic, beyer2024paligemma} to robotic control. RT series~\cite{brohan2022rt, brohan2023rt, belkhale2024rt} is the pioneer attempt to use the MLLM for robot manipulation, while OpenVLA~\cite{kim2024openvla} demonstrates scalable, open-source policy learning from diverse robot demonstrations. $\pi$ series~\cite{black2024pi_0, intelligence2025pi_, intelligence2025pi06, intelligence2026pi07} combines pretrained vision-language representations with flow matching to generate continuous action trajectories. These approaches~\cite{kim2024openvla, black2024pi_0, li2024cogact, zhang2025dreamvla, liu2025rdt,wen2025dexvla,qu2025spatialvla} establish a strong foundation for language-conditioned manipulation, but their action-learning objectives do not explicitly require persistent reconstruction of the world across decisions. MemoryVLA~\cite{shi2025memoryvla} addresses temporal dependencies through a perceptual-cognitive memory bank, demonstrating the value of retaining and retrieving historical context. Our work focuses on persistent spatiotemporal state within world action models: spatially grounded world state and temporal state summaries jointly support action generation beyond the immediate observation window.


\ptitle{World Action Models.}
World action models (WAMs)~\cite{du2023learning, feng2025vidar, hu2024video, cheang2024gr, bi2026motus, yuan2026fast} couple policy learning with environmental dynamics prediction. While early approaches~\cite{du2023learning, feng2025vidar, bharadhwaj2024gen2act} infer actions from generated visual plans via inverse dynamics, unified architectures~\cite{hu2024video, tian2025predictive, pai2025mimic, liang2025video, cheang2024gr, bi2026motus} jointly denoise video and actions, with Fast-WAM~\cite{yuan2026fast} bypassing test-time video generation. Recent works further incorporate richer modalities and temporal context: X-WAM~\cite{guo2026unified} and Flex-$\pi$~\cite{yan2026flex} integrate depth or pointmap streams, while Mem4Act~\cite{zhang2026mem4act} and DiM-WAM~\cite{wang2026dim} introduce latent memory and historical conditioning for long-horizon control. However, these methods either rely on transient 3D inputs or compress 2D history without geometric consolidation. In contrast, \method{} formulates a world-state-action model with spatiotemporal state, regularized by a training-only world state decoder for complete scene awareness.

\ptitle{3D Modeling for Robot Manipulation.}
Explicit geometry provides spatial priors for robotic manipulation. PerAct~\cite{shridhar2023perceiver}, RVT~\cite{goyal2023rvt}, DP3~\cite{ze20243d}, and 3D Diffuser Actor~\cite{ke20243d} leverage 3D scene representations for action prediction. GeoVLA~\cite{sun2025geovla}, PointVLA~\cite{li2026pointvla}, 4D-VLA~\cite{zhang20254d}, and BridgeVLA~\cite{li2025bridgevla} further incorporate depth or point-cloud observations into VLA models, while SpatialVLA~\cite{qu2025spatialvla} and Evo-0~\cite{lin2025evo} derive spatial information from RGB images using pretrained geometric models. Beyond perception, 3D-VLA~\cite{zhen20243d} predicts goal images and point clouds, X-WAM~\cite{guo2026unified} jointly generates RGB-D videos and actions, and WAM4D~\cite{li2026wam4d} introduces future-depth supervision through spatial register tokens for efficient action inference. Moving beyond transient perception, \method{} introduces persistent spatiotemporal state modeling, coupling a revisable world state with episodic summaries to overcome spatial occlusions and intermittent observations for joint world-action generation.
\section{Method}
\label{sec:method}

\subsection{Overview of \method{}}

\ptitle{Problem Formulation.}
We formulate robotic manipulation as sequential decision-making under partial observability. At each decision step $t$, the robot receives multi-view RGB-D observations 
$o_t = \left\{ I_t^v, D_t^v, K_t^v, T_{c\rightarrow w,t}^v \right\}_{v=1}^V$, 
proprioceptive state $p_t$, and a language instruction $\ell$. Here, $I_t^v$ and $D_t^v$ denote the RGB image and metric depth of view $v$, while $K_t^v$ and $T_{c\rightarrow w,t}^v$ specify its camera intrinsics and transformation into a shared world frame. Notably, depth $D_t^v$ and extrinsics $T_{c\rightarrow w,t}^v$ can be either hardware-sensed or estimated via 3D foundation models~\cite{lin2025depth, bhat2023zoedepth, wang2025vggt}. Our objective is to learn a policy that generates an action chunk of horizon $N$ conditioned on current observations and persistent world state:
\begin{equation}
A_{t+1:t+N}  \sim
\pi_\theta\left(\cdot\mid o_t,p_t,\ell,\mathcal M_t,\mathcal H_t\right).
\end{equation}
To retain information beyond the immediate observation window, \method{} maintains two complementary state memories:
\begin{equation}
\mathcal{M}_t = \left\{ (q, m_q, s_q) \right\}, \qquad
\mathcal{H}_t = \left\{ (f_i, \bar{C}_i) \right\}_{i < t}.
\end{equation}
The persistent spatial bank $\mathcal{M}_t$ stores accumulated 3D features $m_q$ at active voxel coordinates $q$, where $s_q$ records the last update timestamp. The episodic memory $\mathcal{H}_t$ retains compact state summaries $\bar{C}_i$ from earlier steps, paired with their capture step indices $f_i$ for relative temporal encoding. Together, they provide a revisable 4D scene representation and a compact interaction history, which are updated throughout each rollout and reset at episode boundaries.

\subsection{State Evolution}
\label{sec:spatial_state_readout}

State Evolution maintains a persistent spatial world state by integrating
visual features across views and time in a shared 3D voxel bank.
Geometry-grounded updates incorporate new observations, while
visibility-guided revision removes stale evidence and preserves
temporarily unobserved regions.
A query-based readout converts the retained features
into a fixed number of spatial state tokens, providing the world-action
backbone with accumulated spatial context under a constant token budget.

\ptitle{Geometry-Grounded State Updating.}
Let $Z=E_{\mathrm{VAE}}(I)\in\mathbb{R}^{h\times w\times c}$ denote the current-frame visual latent map. Each cell $(i,j)$ corresponds to a center pixel $(u_j,v_i)$ in the aligned depth, with $u_j\!=\!\lfloor(j+\tfrac12)W_\text{img}/w\rfloor$ and $v_i\!=\!\lfloor(i+\tfrac12)H_\text{img}/h\rfloor$. We back-project this pixel into the shared world frame:
\begin{equation}
x^w=R_{c\rightarrow w}\left(D(v_i,u_j)K^{-1}[u_j,v_i,1]^\top\right)
+t_{c\rightarrow w},
\label{eq}
\end{equation}
where $D(v_i,u_j)$ is the metric depth along the camera's optical axis, $K$ is the intrinsic matrix for the processed image, and $(R_{c\rightarrow w},t_{c\rightarrow w})$ defines the camera-to-world transformation. The position $x^w$ geometrically anchors $Z_{ij}$, enabling feature alignment and fusion across views and time.


\noindent\emph{(i) Spatial-Grounded Consolidation.} \enspace
We fuse visual features across views and time in a shared voxel grid~\cite{curless1996volumetric}. Each lifted position is assigned to voxel $q(x^w)=\lfloor(x^w-b)/\delta\rfloor$, where $\delta$ is the voxel size and $b$ is the lower workspace bound. Features within voxel $q$ are averaged across valid views to obtain $\hat m_q$, which updates the stored state:
\begin{equation}
m_q \leftarrow
\begin{cases}
\hat m_q, & q \notin \mathcal M,\\
\alpha m_q+(1-\alpha)\hat m_q, & q \in \mathcal M,
\end{cases}
\label{eq2}
\end{equation}
\noindent where $\mathcal{M}$ denotes the prior occupied voxel indices, $\alpha$ weights historical against current evidence, and $s_q \leftarrow f$ tracks the latest source frame. The updated state integrates new evidence into previously observed regions, maintaining persistent spatial context for world-action generation.

\noindent\emph{(ii) Visibility-guided revision.} \enspace
We use free-space evidence to remove stale geometry while retaining temporarily invisible regions. For voxel $q$ and view $v$, let $\Omega_q^v$ enclose its projected extent and $z_{q,\max}^v$ denote the camera-axis depth of its farthest corner. Free-space evidence is defined as
\begin{equation}
F_q^v =
\mathbbm{1}\left[
\mathcal V_q^v
\land
\min_{u\in\Omega_q^v}D^v(u)
> z_{q,\max}^v+\epsilon
\right],
\end{equation}
where $\mathcal V_q^v$ indicates full coverage by valid depth measurements and $\epsilon$ is a safety margin. Let $S_q^v$ indicate a compatible surface observation (i.e., measured depth falls within the voxel bounds). We prune voxel $q$ when $P_q = (\bigvee_v F_q^v) \land \neg(\bigvee_v S_q^v)$, meaning free-space evidence is confirmed by at least one view without any conflicting surface evidence. Occlusion or incomplete visibility alone does not trigger pruning. To bound storage, we expire entries with age $t-s_q\ge L$ and evict the least recently updated ones when capacity is exceeded.

\noindent\emph{(iii) Geometry-Aware Feature Encoding.} \enspace
For each retained voxel $q$, we combine its visual feature $m_q$ with a learned embedding of its world-space center $x_q$:
\begin{equation}
U_t=\left\{
g\bigl(m_q+e(x_q)\bigr)
\right\}_{q\in\mathcal M_t},
\end{equation}
where $e$ is a 3D position encoder and $g$ is a feature projection. This encoding associates accumulated visual evidence with explicit spatial locations, allowing the reader to aggregate features grounded in a shared world frame.

\noindent\emph{(iv) Query-Based World Token Retrieval.} \enspace
To read the spatial bank, we adopt a query-based attention bottleneck. Starting from a shared set of learned queries $Q_t^{(0)}=Q_{\mathrm{slot}}$, the reader iteratively updates these queries:
\begin{equation}
    Q_t^{(\ell)} = \mathcal{B}_{\ell}\left(Q_t^{(\ell-1)}, U_t; \mu_t\right), \quad \ell=1,\ldots,L,
\end{equation}
where each block $\mathcal{B}_{\ell}$ applies self-attention for inter-query interaction, masked cross-attention guided by $\mu_t$ to retrieve valid spatial features, and a residual feed-forward network. After $L$ blocks, the refined queries are projected to form the world tokens $W_t = g_{\mathrm{out}}(Q_t^{(L)}) \in \mathbb{R}^{N_w \times d}$. Recomputing $W_t$ at each step decouples persistent memory accumulation from fixed-budget representation, effectively routing global spatial context into the world-action backbone.

\subsection{State Retention}
\label{sec:episodic_state_evolution}
As the spatial state evolves, new observations can overwrite evidence from earlier interactions. To preserve this temporal context, we retain compact summaries of recent states alongside selected summaries from the longer history.

\ptitle{Local--Global State Recalling.}
As interactions change the scene, spatial updates can overwrite earlier
configurations that remain relevant to the task. To retain this history
under a fixed token budget, we summarize the spatial state at each
decision step and retain snapshots at two timescales. Recent snapshots
preserve the sequence of local changes, while selected historical
snapshots provide access to distinct configurations from earlier in
the episode.

\noindent\emph{(i) Proprioception-conditioned world summarization.}\enspace
At step $t$, we condition $k$ learnable summary queries $Q_{\mathrm{sum}}$
on the robot's current configuration. We project the clean proprioceptive
embedding $e_t = E_{\mathrm{prop}}(p_t)$ into the query space and broadcast
it across the $k$ slots, yielding
$\widetilde{Q}_t = Q_{\mathrm{sum}} + \psi(e_t)$, where $\psi$ applies
layer normalization followed by a linear projection. The
queries attend to the current spatial tokens $W_t$ to form a compact
state snapshot:
\begin{equation}
    \bar{C}_t =
    \mathcal{B}_{\mathrm{sum}}\bigl(\widetilde{Q}_t, g_w(W_t)\bigr)
    \in \mathbb{R}^{k \times d},
    \label{eq:world_summarization}
\end{equation}
where $g_w$ projects $W_t$ into the bottleneck space and
$\mathcal{B}_{\mathrm{sum}}$ consists of multi-head cross-attention,
a residual feed-forward network, and an output projection.

\noindent\emph{(ii) Recent and historical snapshot selection.}\enspace
A rolling buffer retains the $K_r$ most recent snapshots, including
the current one. As each new snapshot enters a full buffer, the oldest
moves into the historical candidate pool $\mathcal{A}$. When
$|\mathcal{A}| > K_h$, we select $K_h$ snapshots by farthest-point
sampling (FPS)~\cite{qi2017pointnet++}. We pool the tokens of each
candidate $\bar{C}_i$ into an $\ell_2$-normalized descriptor
$d_i = \rho(\bar{C}_i)$. Starting with the episode's initial snapshot
in $\mathcal{S}$, we iteratively add the candidate farthest from its
nearest selected neighbor:
\begin{equation}
    i^\star =
    \arg\max_{i \in \mathcal{A} \setminus \mathcal{S}}
    \min_{j \in \mathcal{S}} \left(1 - d_i^\top d_j\right).
    \label{eq:historical_selection}
\end{equation}
This selection favors distinct historical configurations when many
snapshots describe a similar scene.
For each retained snapshot $\bar{C}_i$, we encode its age relative to
the current frame $f_t$ using a sinusoidal embedding,
$\widetilde{C}_{i,t} = \bar{C}_i + \phi(f_t - f_i)$, where $f_i$ is
the snapshot's capture frame. We concatenate the historical and recent
snapshots in chronological order to form the temporal state tokens
$T_t \in \mathbb{R}^{(K_h + K_r)k \times d}$ and mask unfilled slots
during attention.

\subsection{World-State-Action Modeling}
\label{sec:integration}

We condition joint world-action modeling on persistent world state by prepending the temporal state tokens $H_t$ and spatial state $W_t$ to the noisy video $V_t^\tau$, proprioception $P_t^\tau$, and action $A_t^\tau$ tokens:
\begin{equation}
S_t^\tau = [T_t; W_t; V_t^\tau; P_t^\tau; A_t^\tau].
\end{equation}
Guided by a structured attention mask, the video and action streams directly attend to persistent world state.

\ptitle{State-to-World Prediction.}
Because video-action supervision alone cannot guarantee visually grounded world tokens, we introduce a lightweight, training-only decoder to supervise both current scene geometry and near-future dynamics. Rather than reconstructing high-frequency pixels, the decoder predicts coarse multi-view latent features from the projected final-layer world hidden states $M_t = g_{\mathrm{dec}}(H_{W,t}^L)$. For each camera view $v$ and target step $\tau \in \mathcal{T} = \{t, t+\Delta\}$, we construct a spatial query grid $Q_{\tau,v}$ conditioned on view identity, 2D grid coordinates, camera parameters, proprioception $p_t$, and the temporal offset $\tau - t$. The decoder predicts the target latents via cross-attention:
\begin{equation}
\widehat{F}_{\tau, v} = D_{\mathrm{state}}\!\left(Q_{\tau,v},\, M_t\right) \in \mathbb{R}^{M \times d_{\mathrm{vae}}},
\label{eq:world_decoder}
\end{equation}
where $M$ is the number of coarse grid cells and $\Delta$ is the foresight horizon. Crucially, our structured attention mask isolates $W_t$ from the noisy tokens ($V_t^\tau, P_t^\tau, A_t^\tau$), preventing target leakage and compelling the spatial state pathway to encode predictive, visually grounded representations.

\ptitle{Joint Training Objective.}
We jointly optimize flow-matching losses for video, action, and proprioception generation with foresight-guided latent alignment:
\begin{equation}
\mathcal{L}
= \lambda_1\mathcal{L}_{\mathrm{video}}
+ \lambda_2\mathcal{L}_{\mathrm{action}}
+ \lambda_3\mathcal{L}_{\mathrm{prop}}
+ \lambda_4\mathcal{L}_{\mathrm{world}}.
\label{eq:total_loss}
\end{equation}
Rather than static reconstruction, $\mathcal{L}_{\mathrm{world}}$ aligns decoded state predictions $\widehat{F}_{\tau,v}$ across current and future target steps $\tau \in \mathcal{T} = \{t, t+\Delta\}$ with spatially pooled frozen-VAE targets $F_{\tau,v}^{\star} = \operatorname{AvgPool}(E_{\mathrm{VAE}}(I_{\tau}^v))$. We minimize the mean cosine distance over all $V$ views, horizons $\tau \in \mathcal{T}$, and $M$ coarse grid cells:
\begin{equation}
\mathcal{L}_{\mathrm{world}}
= \frac{1}{|\mathcal{T}| V M}
\sum_{\tau \in \mathcal{T}}\sum_{v=1}^{V}\sum_{p=1}^{M}
\left[1 - \cos\left(\widehat{F}_{\tau,v,p}, F_{\tau,v,p}^{\star}\right)\right].
\label{eq:world_loss}
\end{equation}
Omitted at deployment, this auxiliary supervision grounds the persistent state in holistic 3D geometry and forward scene dynamics with zero inference overhead.

\begin{table*}[htbp]
    \centering
    \footnotesize
    \setlength{\tabcolsep}{3pt}
    \begin{adjustbox}{width=\textwidth,center}
    \begin{tabular}{
    >{\centering\arraybackslash}m{2.6cm}
    *{14}{c}
    *{2}{>{\columncolor{oursblue!14}}c}
}
      \toprule
      \multirow{2}{*}{\textbf{Task}}
      & \multicolumn{2}{c}{$\pi_{0.5}$~\cite{intelligence2025pi_}}
      & \multicolumn{2}{c}{X-VLA~\cite{zheng2026x}}
      & \multicolumn{2}{c}{Motus~\cite{bi2026motus}}
      & \multicolumn{2}{c}{GigaWorld~\cite{ni2026gigaworld}}
      & \multicolumn{2}{c}{X-WAM~\cite{guo2026unified}}
      & \multicolumn{2}{c}{Fast-WAM~\cite{yuan2026fast}}
      & \multicolumn{2}{c}{FlowWAM~\cite{chen2026flowwam}}
      & \multicolumn{2}{>{\columncolor{oursblue!14}}c}{\textbf{StateWAM}} \\
      & \emph{Clean} & \emph{Rand.}
      & \emph{Clean} & \emph{Rand.}
      & \emph{Clean} & \emph{Rand.}
      & \emph{Clean} & \emph{Rand.}
      & \emph{Clean} & \emph{Rand.}
      & \emph{Clean} & \emph{Rand.}
      & \emph{Clean} & \emph{Rand.}
      & \emph{Clean} & \emph{Rand.} \\
      \midrule
      Adjust Bottle
      & 79.0 & 83.0 & \textbf{100.0} & 99.0 & 89.0 & 93.0
      & \textbf{100.0} & \textbf{100.0} & \textbf{100.0} & 99.0
      & \textbf{100.0} & \textbf{100.0} & 99.0 & \textbf{100.0} & \textbf{100.0} & \textbf{100.0} \\
      Beat Block Hammer
      & 63.0 & 50.0 & 92.0 & 88.0 & 95.0 & 88.0
      & 86.0 & 86.0 & 98.0 & 96.0
      & \textbf{99.0} & 97.0 & \textbf{99.0} & \textbf{100.0} & \textbf{99.0} & \textbf{100.0} \\
      Grab Roller
      & 90.0 & 89.0 & \textbf{100.0} & \textbf{100.0}
      & \textbf{100.0} & \textbf{100.0}
      & \textbf{100.0} & \textbf{100.0}
      & \textbf{100.0} & \textbf{100.0}
      & \textbf{100.0} & \textbf{100.0}
      & \textbf{100.0} & 99.0 & \textbf{100.0} & \textbf{100.0} \\
      Handover Mic
      & 28.0 & 18.0 & 0.0 & 0.0 & 78.0 & 63.0
      & 72.0 & 72.0 & 88.0 & 89.0
      & 99.0 & \textbf{100.0} & 99.0 & 99.0 & \textbf{100.0} & \textbf{100.0} \\
      Hanging Mug
      & 3.0 & 3.0 & 23.0 & 27.0 & 38.0 & 38.0
      & 16.0 & 12.0 & 46.0 & 55.0
      & 58.0 & 62.0 & 65.0 & 68.0 & \textbf{68.0} & \textbf{71.0} \\
      Lift Pot
      & 0.0 & 0.0 & 99.0 & \textbf{100.0} & 96.0 & 99.0
      & 98.0 & 98.0 & \textbf{100.0} & 99.0
      & \textbf{100.0} & \textbf{100.0} & 98.0 & \textbf{100.0} & \textbf{100.0} & \textbf{100.0} \\
      Move Can Pot
      & 29.0 & 27.0 & 89.0 & 86.0 & 34.0 & 74.0
      & 76.0 & 78.0 & 80.0 & 84.0
      & 90.0 & 88.0 & 96.0 & 97.0 & \textbf{97.0} & \textbf{98.0} \\
      ......(50 tasks)
      & & & & & & & & & & & & & & & & \\
      Place Burger Fries
      & 66.0 & 70.0 & 94.0 & 94.0 & 98.0 & 98.0
      & 98.0 & 96.0 & 97.0 & 99.0
      & 96.0 & 99.0 & \textbf{99.0} & 99.0 & \textbf{99.0} & \textbf{100.0} \\
      Place Container Plate
      & 71.0 & 78.0 & 97.0 & 95.0 & \textbf{98.0} & 99.0
      & \textbf{98.0} & 96.0 & \textbf{98.0} & \textbf{100.0}
      & 96.0 & \textbf{100.0} & \textbf{98.0} & 98.0 & \textbf{98.0} & \textbf{100.0} \\
      Place Empty Cup
      & 75.0 & 86.0 & \textbf{100.0} & 98.0 & 99.0 & 98.0
      & 90.0 & 90.0 & 98.0 & 99.0
      & \textbf{100.0} & \textbf{100.0}
      & \textbf{100.0} & \textbf{100.0} & \textbf{100.0} & \textbf{100.0} \\
      Place Mouse Pad
      & 21.0 & 26.0 & 70.0 & 70.0 & 66.0 & 68.0
      & 88.0 & 90.0 & 84.0 & 86.0
      & 83.0 & 89.0 & 96.0 & 94.0 & \textbf{97.0} & \textbf{96.0} \\
      Put Bottles Dustbin
      & 12.0 & 9.0 & 74.0 & 77.0 & 81.0 & 79.0
      & 72.0 & 70.0 & 85.0 & 95.0
      & 95.0 & 90.0 & 96.0 & 94.0 & \textbf{97.0} & \textbf{96.0} \\
      Scan Object
      & 42.0 & 38.0 & 14.0 & 36.0 & 67.0 & 66.0
      & 60.0 & 64.0 & 86.0 & 79.0
      & 89.0 & 92.0 & 92.0 & 94.0 & \textbf{94.0} & \textbf{95.0} \\
      Stack Blocks Two
      & 48.0 & 56.0 & 92.0 & 87.0 & \textbf{100.0} & 98.0
      & \textbf{100.0} & 94.0 & \textbf{100.0} & \textbf{100.0}
      & \textbf{100.0} & \textbf{100.0}
      & \textbf{100.0} & \textbf{100.0} & \textbf{100.0} & \textbf{100.0} \\
      Stack Bowls Two
      & 78.0 & 66.0 & 96.0 & 93.0 & \textbf{98.0} & \textbf{98.0}
      & 96.0 & 92.0 & \textbf{98.0} & \textbf{98.0}
      & 92.0 & \textbf{98.0} & 95.0 & 95.0 & \textbf{98.0} & 97.0 \\
      \midrule
      \textbf{Average (\%)}
      & 43.0 & 43.8 & 72.9 & 72.8 & 88.7 & 87.0
      & 86.4 & 85.0 & 89.8 & 90.7 & 91.9 & 91.8
      & 92.9 & 92.1 & \textbf{93.6} & \textbf{93.1} \\
      \bottomrule
    \end{tabular}
    \end{adjustbox}
    \vspace{1mm}
    \caption{\textbf{Quantitative comparison on the RoboTwin 2.0 benchmark.} Success rates (\%) are reported under \emph{Clean} and \emph{Random} settings, with averages computed over all 50 tasks. Full per-task results are provided in Appendix Table.}
    \label{tab:robotwin-short}
\end{table*}

\section{Experiments}
\label{sec:experiments}

\subsection{Experimental Setups}

\ptitle{Implementation Details.}
We train StateWAM with PyTorch and DeepSpeed on 8 NVIDIA A800 GPUs in BF16 precision. A per-GPU batch size of 2 with 8-step gradient accumulation yields a global batch size of 128. We use AdamW for 40k optimization steps, with a peak learning rate of $10^{-5}$, weight decay of $0.01$. StateWAM builds on Wan2.2-5B and takes multi-view RGB inputs at $256\times320$ resolution. For 3D lifting, metric depth is estimated via a fine-tuned Depth Anything 3~\cite{lin2025depth}, while extrinsics are computed from end-effector poses and hand-eye matrices. 

\ptitle{Simulation and Real-World Benchmarks.}
We evaluate \method{} on RoboTwin~2.0~\cite{chen2025robotwin}, RMBench~\cite{chen2026rmbench}, and four real-world long-horizon tasks. RoboTwin~2.0 tests general bimanual manipulation across $50$ tasks under \emph{Clean} and \emph{Random} settings, while RMBench~\cite{chen2026rmbench} evaluates historical reasoning across nine memory-dependent tasks. To further stress-test persistent world state modeling, we evaluate the robustness under intermittent camera outages and blackouts, as well as real-world multi-stage manipulation under partial observability. We report success rates (\%) across all settings, with full details in the Appendix.

\subsection{Simulation Evaluation on RoboTwin 2.0}

\ptitle{Implementation Setup.}
On RoboTwin~2.0~\cite{chen2025robotwin}, a unified \method{} policy is trained across all $50$ tasks for $40$k optimization steps using $27,500$ demonstrations. We evaluate the final checkpoint over $100$ rollouts per task under both \emph{Clean} and \emph{Random} settings, maintaining spatial and episodic memories online throughout each rollout.

\ptitle{Evaluation Results.}
As shown in Table~\ref{tab:robotwin-short}, \method{} achieves state-of-the-art average success rates of $93.6\%$ under \emph{Clean} and $93.1\%$ under \emph{Random}, surpassing the strongest baseline, FlowWAM~\cite{chen2026flowwam}, by $0.7$ and $1.0$ pp, respectively. Compared with the representative 4D model X-WAM~\cite{guo2026unified}, \method{} improves average success by $3.8$ and $2.4$ pp, with particularly pronounced gains on tasks demanding fine-grained 3D alignment under occlusion, such as \emph{Hanging Mug} ($+22.0$ / $+16.0$ pp) and \emph{Move Can Pot} ($+17.0$ / $+14.0$ pp). Moreover, the minimal $0.5$ pp drop from \emph{Clean} to \emph{Random} highlights the strong robustness of persistent world state modeling against environmental variations across diverse bimanual tasks.

\begin{figure*}[t]
    \centering{\includegraphics[width=1.0\textwidth]{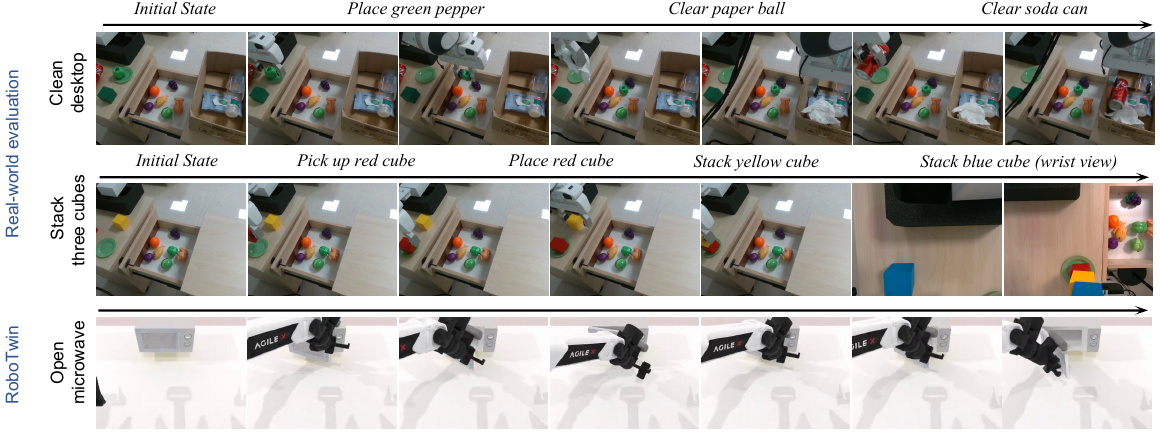}}  
    \vspace{1mm}
    \caption{
    Qualitative results of \method{} on real-world evaluation and RoboTwin 2.0 benchmark.
    }
    \label{fig:qr_}
 \end{figure*}
 
\begin{table*}[t]
\centering
\resizebox{\textwidth}{!}{
\begin{tabular}{ll*{9}{c}>{\columncolor{oursblue!14}}c}
\toprule
Task & TMC & DP~\cite{chi2025diffusion} & ACT~\cite{zhao2023learning} & \(\pi_{0.5}\)~\cite{intelligence2025pi_} & X-VLA~\cite{zheng2026x} & Mem-0~\cite{chen2026rmbench}
& Fast-WAM~\cite{yuan2026fast} & LingBot-VA~\cite{li2026causal} & DiM-WAM~\cite{wang2026dim}
& Mem4Act~\cite{zhang2026mem4act} & \textbf{StateWAM} \\
\midrule
Observe and Pick Up & \(M(1)\) & 1.0 & 1.0 & 9.0 & 9.0 & 4.0 & 2.0 & 4.0 & 13.0 & 22.0 & \textbf{25.0} \\
Rearrange Blocks & \(M(1)\) & 0.0 & 29.0 & 13.0 & 13.0 & 89.0 & 0.0 & 63.0 & 99.0 & 99.0 & \textbf{100.0} \\
Put Back Block & \(M(1)\) & 0.0 & 0.0 & 11.0 & 18.0 & 90.0 & 0.0 & 41.0 & 98.0 & \textbf{100.0} & \textbf{100.0} \\
Swap Blocks & \(M(1)\) & 11.0 & 2.0 & 24.0 & 16.0 & 67.0 & 3.0 & 38.0 & 96.0 & \textbf{100.0} & 99.0 \\
Swap T & \(M(1)\) & 20.0 & 2.0 & 15.0 & 3.0 & 14.0 & 9.0 & 25.0 & \textbf{97.0} & 63.0 & 95.0 \\
\(M(1)\) Average & -- & 6.4 & 6.8 & 14.4 & 11.8 & 52.8 & 2.8 & 34.2 & 80.6 & 76.8 & \textbf{83.8} \\
\midrule
Battery Try & \(M(n)\) & 10.0 & 19.0 & 16.0 & 26.0 & 28.0 & 5.0 & 33.0 & 48.0 & 29.0 & \textbf{52.0} \\
Blocks Ranking Try & \(M(n)\) & 10.0 & 0.0 & 6.0 & 1.0 & 18.0 & 17.0 & 48.0 & 87.0 & 26.0 & \textbf{89.0} \\
Cover Blocks & \(M(n)\) & 0.0 & 0.0 & 0.0 & 2.0 & 68.0 & 0.0 & 42.0 & 56.0 & \textbf{100.0} & 72.0 \\
Press Button & \(M(n)\) & 0.0 & 0.0 & 0.0 & 0.0 & 0.0 & 0.0 & 19.0 & 34.0 & 10.0 & \textbf{35.0} \\
\(M(n)\) Average & -- & 5.0 & 4.8 & 5.5 & 7.3 & 28.5 & 5.5 & 35.5 & 56.3 & 41.3 & \textbf{62.0} \\
\midrule
Overall Average & -- & 5.8 & 5.9 & 10.4 & 9.8 & 42.0 & 4.0 & 34.8 & 69.8 & 61.0 & \textbf{74.1} \\
\bottomrule
\end{tabular}}
\vspace{1mm}
\caption{\textbf{Quantitative comparison on the RMBench benchmark.}
Success rates (\%) are reported for memory-dependent manipulation tasks. TMC denotes the task-memory categories ($M(1)$ and $M(n)$). 
}
\label{tab:rmbench_main}
\end{table*}

\subsection{Simulation Evaluation on RMBench}

\ptitle{Implementation Setup.}
RMBench~\cite{chen2026rmbench} categorizes its nine tasks into single-step ($M(1)$) and multi-step ($M(n)$) memory dependencies. Following the standard protocol~\cite{chen2026rmbench}, we train \method{} for $4,000$ optimization steps using $50$ demonstrations per task and evaluate over $100$ rollouts per task, reporting per-task and overall success rates.

\ptitle{Evaluation Results.}
As shown in Table~\ref{tab:rmbench_main}, \method{} achieves the highest overall success rate of $74.1\%$, outperforming the strongest WAM baseline, DiM-WAM~\cite{wang2026dim}, by $4.3$ pp and the memory-based baseline, Mem4Act~\cite{zhang2026mem4act}, by $13.1$ pp. While memoryless reactive policies largely fail across the benchmark ($\le 10.4\%$), \method{} attains $83.8\%$ on $M(1)$ and $62.0\%$ on the more demanding $M(n)$ category, widening its lead over DiM-WAM from $3.2$ to $5.7$ pp as memory complexity increases. Most notably, on multi-step sequential reasoning tasks where Mem4Act degrades sharply, \method{} maintains strong performance, such as \emph{Blocks Ranking Try} ($89.0\%$ vs.\ $26.0\%$) and \emph{Press Button} ($35.0\%$ vs.\ $10.0\%$), validating our persistent world state modeling for long-horizon historical reasoning.

\begin{table}[t]
  \centering
  \renewcommand{\arraystretch}{1.0}
  \resizebox{0.7\linewidth}{!}{
    \begin{tabular}{
      l *{4}{c} c
    }
      \toprule
      {{\makecell[c]{Method}}}
        
        & \makecell[c]{Pick Up \\ Twice}
        & \makecell[c]{Move Cubes \\ Across Desk}
        & \makecell[c]{Clean\\Desk}
        & \makecell[c]{Stack Three\\Cubes}
        & \makecell[c]{Avg. } \\
      \midrule

      $\pi_{0.5}$ & 26.0 &  32.0 & 22.0 & 30.0 & 27.5 \\
      X-WAM & 18.0 &  34.0 & 16.0 & 36.0 & 26.0 \\
      \rowcolor{oursblue!14}{\textbf{StateWAM (Ours)}} & \textbf{72.0} & \textbf{70.0} & \textbf{64.0} & \textbf{68.0} & \textbf{68.5} \\
      \bottomrule
    \end{tabular}
  }
  \vspace{1mm}
  \caption{\textbf{Results on the real-world long-horizon tasks.} 
    We report average success rates (\%) over 50 trials for each task.}
  \label{tab:real2}
\end{table}


\subsection{Real-World Evaluation}

\ptitle{Implementation Setup.}
We evaluate \method{} on four real-world long-horizon tasks (\emph{Pick Up Twice}, \emph{Move Cubes Across Desk}, \emph{Clean Desk}, and \emph{Stack Three Cubes}), covering repeated actions, ordered manipulation, and fine-grained spatial manipulation. Trained with $30$ real-world demonstrations per task, \method{} is compared against $\pi_{0.5}$~\cite{intelligence2025pi_} and X-WAM~\cite{guo2026unified} over $50$ trials per task under matched initial configurations and instructions.

\ptitle{Evaluation Results.}
As shown in Table~\ref{tab:real2} and Fig.~\ref{fig:qr_}, \method{} achieves a $68.5\%$ average success rate, outperforming $\pi_{0.5}$~\cite{intelligence2025pi_} and X-WAM~\cite{guo2026unified} by $41.0$ and $42.5$ pp, respectively. On \emph{Move Cubes Across Desk}, which entails severe viewpoint shifts and target out-of-view intervals, \method{} more than doubles the success rate of X-WAM ($70.0\%$ vs.\ $34.0\%$), validating our persistent spatial state in retaining occluded and out-of-view geometry. Similarly, on the multi-stage \emph{Clean Desk} task, \method{} surges from $16.0\%$ (X-WAM) to $64.0\%$, while also achieving substantial gains on \emph{Pick Up Twice} ($+54.0$ pp) and \emph{Stack Three Cubes} ($+32.0$ pp), confirming that episodic state summaries effectively prevent historical forgetting and support fine-grained control over extended horizons.

\begin{table*}[htbp]
      \centering
      \footnotesize
      \setlength{\tabcolsep}{4pt}
      \resizebox{\linewidth}{!}{
      \begin{tabular}{@{}l c *{12}{c}@{}}
        \toprule
        & & \multicolumn{4}{c}{Head-camera outage}
          & \multicolumn{4}{c}{Single-wrist-camera outage}
          & \multicolumn{4}{c}{All-view blackout} \\
        \cmidrule(lr){3-6}
        \cmidrule(lr){7-10}
        \cmidrule(lr){11-14}
        Method & Uninterrupted
          & $L=1$ & $L=2$ & $L=4$ & Recurring
          & $L=1$ & $L=2$ & $L=4$ & Recurring
          & $L=1$ & $L=2$ & $L=4$ & Recurring \\
        \midrule
        X-WAM~\cite{guo2026unified}
          & 73.9
          & \textbf{70.8} & 66.5 & 61.5 & 61.1
          & 70.9 & 67.8 & 62.8 & 66.6
          & 63.6 & 55.0 & 47.6 & 53.3 \\
        StateWAM w/o world state
          & 69.8
          & 64.9 & 62.6 & 57.0 & 56.8
          & 65.1 & 63.6 & 58.1 & 64.0
          & 60.3 & 52.5 & 43.3 & 49.3 \\
        \rowcolor{oursblue!14} StateWAM (Ours)
          & \textbf{74.9}
          & \textbf{70.8} & \textbf{68.3}
          & \textbf{64.6} & \textbf{64.9}
          & \textbf{73.0} & \textbf{70.3}
          & \textbf{64.8} & \textbf{70.0}
          & \textbf{70.0} & \textbf{64.3}
          & \textbf{59.9} & \textbf{58.1} \\
        \bottomrule
    \end{tabular}
    }
    \vspace{1mm}
  \caption{\textbf{Zero-shot robustness to visual interruptions on RoboTwin~2.0.}
      Success rates (\%) are averaged across eight tasks ($100$ trials per task), where $L$ denotes the outage duration in decision steps and recurring outages last $2$ steps every $6$ decision steps.
      The ablated variant removes both persistent spatial and episodic state tokens, relying solely on immediate observations.}  
      \label{tab:intermittent_observations}
  \end{table*}

\subsection{Robustness to Visual Interruptions}
\label{sec:Intermittent}

\ptitle{Implementation Setup.}
We conduct zero-shot evaluations on eight RoboTwin~2.0~\cite{chen2025robotwin} tasks (\emph{Clean}) under three visual interruption modes: head-camera outages, single-wrist-camera outages, and all-view blackouts. Following two fully observed initial steps, outages either occur at pre-sampled steps for $L \in \{1, 2, 4\}$ decision steps or recur for $2$ steps every $6$ decision steps. During outages, affected RGB views are masked with black frames and excluded from depth-based spatial updates, while proprioception and language instructions remain intact. We compare \method{} against X-WAM~\cite{guo2026unified} and a memory-ablated variant without persistent world state across $100$ trials per task under matched seeds and outage schedules.

\begin{wrapfigure}{r}{0.50\linewidth}
    \centering
    \includegraphics[width=\linewidth]{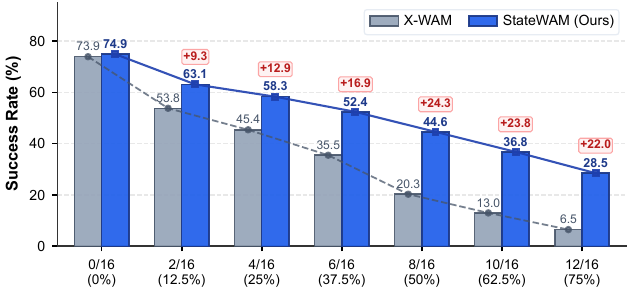}
    \caption{\textbf{Success rates under recurring all-view blackouts
    of $k$ per $16$ decision steps} (duty cycle in parentheses).}
    \label{fig:blackout_duration}
\end{wrapfigure}
\ptitle{Evaluation Results.}
As shown in Table~\ref{tab:intermittent_observations}, \method{} consistently achieves the highest success rates across all outage regimes, with smaller performance drops in most settings, improving upon X-WAM~\cite{guo2026unified} under uninterrupted observations ($74.9\%$ vs.\ $73.9\%$). Under partial view losses (recurring head- or wrist-camera outages), \method{} reaches $64.9\%$ and $70.0\%$ ($+3.8$ and $+3.4$~pp over X-WAM) by distilling preserved 3D geometry via query-based spatial readout. This advantage becomes decisive under all-view blackouts: at duration $L=4$, X-WAM and the memory-ablated variant drop sharply to $47.6\%$ and $43.3\%$, whereas \method{} sustains $59.9\%$ ($+12.3$ and $+16.6$~pp leads) and retains a $4.8$~pp margin under recurring blackouts ($58.1\%$ vs.\ $53.3\%$). Furthermore, as the blackout ratio scales from $0\%$ ($0/16$) to $75\%$ ($12/16$) in Figure~\ref{fig:blackout_duration}, \method{}'s performance margin expands dramatically---peaking at +24.3 pp when all views are unavailable
for 50\% of decision steps ($44.6\%$ vs.\ $20.3\%$) and maintaining $28.5\%$ ($4.4\times$ X-WAM's $6.5\%$) at a 75\% blackout duty cycle. Such zero-shot resilience confirms that coupling a revisable world state with episodic snapshots effectively bridges severe perceptual blind spots.

\subsection{Ablation Studies}
\label{subsec:ablation}

We ablate key components of \method{} on RoboTwin 2.0, with 100 evaluation episodes per task under both \emph{Clean} and \emph{Random} settings.
All variants share the same initialization, and the results are reported in Table~\ref{tab:ablation}.

\ptitle{World State Modeling.}
As shown in Table~\ref{tab:intermittent_observations}, removing persistent world state altogether (\emph{w/o world state}) degrades uninterrupted success by $5.1$ pp ($74.9\%$ to $69.8\%$) and causes a $16.6$ pp drop under $L=4$ all-view blackouts ($59.9\%$ to $43.3\%$). This confirms that persistent world state modeling is essential for overcoming both routine self-occlusions and severe visual outages.

\ptitle{State Evolution and State Retention.}
Table~\ref{tab:ablation} highlights the indispensable role of spatial and temporal states. 
Only removing spatial state tokens reduces success by 5.5/5.2 percentage points under \emph{Clean}/\emph{Random}, while removing temporal state tokens yields a 2.5/2.7 pp drop.
These results demonstrate the complementary benefits of persistent spatial memory and episodic state summaries.

\ptitle{Proprioception-Conditioned Summarization.}
Removing proprioceptive conditioning from world summarization reduces success by 1.1 and 1.4 percentage points under \emph{Clean} and \emph{Random}, respectively.
This result supports conditioning summary queries on the robot's current state to extract control-relevant world information.

\ptitle{State Content versus Token Capacity.}
To determine whether the gains arise from state modeling or increased sequence length, we replace spatial and temporal state tokens with learnable placeholders while preserving the token count.
Success drops by 4.9/4.8 percentage points under \emph{Clean}/\emph{Random}, indicating that additional token capacity alone cannot account for the improvements.
The gains instead depend on the observation-grounded world content encoded in the state tokens.

\ptitle{State-to-World Prediction.}
Omitting the world state decoder during training degrades success by 4.5 percentage points under both \emph{Clean} and \emph{Random} settings.
This confirms that supervising world tokens through foresight-guided multi-view latent alignment is essential for learning visually grounded and predictive spatial representations beyond what action supervision alone provides.

\begin{table}[t]
      \centering
      \small
      \setlength{\tabcolsep}{10pt}
      \resizebox{0.7\linewidth}{!}{
      \begin{tabular}{lcc}
          \toprule
          Variant &  \emph{Clean} & \emph{Random} \\
          \midrule
          W/o state evolution (spatial state tokens)            & 88.1 & 87.9 \\
          W/o  state retention (temporal state tokens)         & 91.1 & 90.4 \\
          W/o proprio-conditioned summarization  & 92.5 & 91.7 \\
          State tokens $\rightarrow$ learnable placeholders & 88.7 & 88.3 \\
          W/o world state decoder & 89.1 & 88.6 \\
          \rowcolor{oursblue!14} Full StateWAM                &  93.6  &93.1 \\

          \bottomrule
      \end{tabular}
      }
      \vspace{1mm}
    \caption{\textbf{Ablation study on RoboTwin 2.0.} Mean success rates (\%) are reported under \emph{Clean} and \emph{Random} settings.}
  \label{tab:ablation}
  \vspace{-3mm}
\end{table}



\section{Conclusion}
We introduced \method{} to equip world action models with persistent
world state through complementary state evolution and retention.
Geometry-grounded updating revises spatial evidence, while
local--global recalling retains historical context.
Training-only state-to-world prediction supervises these representations
via multi-view latent alignment without decoder overhead at inference.
\method{} achieves $93.6\%/93.1\%$ on RoboTwin~2.0, $74.1\%$ on RMBench,
and $68.5\%$ on real-world tasks, with up to $24.3$ pp gains over X-WAM
under all-view blackouts, demonstrating effective stateful world-action
modeling under partial observability and visual interruptions.

{
    \small
    \bibliographystyle{ieeenat_fullname}
    \bibliography{paper}
}



\beginappendix
\section{Implementation Details}
\label{app:implementation}

\subsection{\method{} Architecture}
\label{app:architecture}

\ptitle{Backbone and Tokenization.}
\method{} builds upon the X-WAM~\cite{guo2026unified} world--action backbone initialized from Wan2.2-TI2V-5B. The joint-attention diffusion transformer comprises $30$ blocks with a hidden dimension $d = 3072$, $24$ attention heads, and a feed-forward inner dimension of $14336$. Visual, proprioceptive, and action tokens are jointly processed within this shared transformer via modality-specific input and output projections. Language instructions $\ell$ are encoded by a frozen UMT5-XXL text encoder and injected via cross-attention, while the video VAE ($E_{\mathrm{VAE}}, D_{\mathrm{VAE}}$) remains frozen throughout training.

For RoboTwin~2.0~\cite{chen2025robotwin}, the model receives $V = 3$ camera views resized to $256 \times 320$. Each training clip consists of $9$ RGB frames sampled at a stride of $4$ source frames, spanning an action horizon of $H = 32$ steps. The frozen video VAE compresses each multi-view clip into $48$-channel latent maps with $3$ temporal steps and a $16 \times 20$ spatial resolution, which are subsequently projected into the $3072$-dimensional backbone space via a $1 \times 2 \times 2$ patchification layer. The current visual observation and current proprioceptive state $p_t$ are fed as noise-free conditioning tokens, whereas future visual latents, proprioceptive states, and actions follow the conditional flow-matching formulation.

\ptitle{Spatiotemporal State Conditioning.}
As formulated in Eq.~(10) of the main paper, \method{} prepends both temporal state tokens $T_t$ and spatial state tokens $W_t$ to the noisy generation tokens, forming the unified sequence
\begin{equation}
S_t^\tau = [T_t; W_t; V_t^\tau; P_t^\tau; A_t^\tau],
\end{equation}
while the spatial-only ablation variant omits $T_t$ (i.e., $S_{t,\mathrm{spatial}}^\tau = [W_t; V_t^\tau; P_t^\tau; A_t^\tau]$). Because 3D spatial coordinates $x_q$ and relative temporal ages $f_t - f_i$ are explicitly embedded within $W_t$ and $T_t$ prior to entering the backbone, state tokens bypass rotary position embeddings (receiving identity rotary transforms). This preserves the pretrained 3D-RoPE positional assignments of the visual, proprioceptive, and action streams.

\ptitle{Attention Masking.}
To support foresight-guided latent alignment via the training-only World State Decoder without target leakage, we enforce a structured causal attention mask within the backbone self-attention layers (illustrated in Fig.~2, bottom-center). Specifically, state tokens ($T_t, W_t$) are restricted to attending only within the persistent state pathway (and to language instructions via cross-attention), whereas downstream generation tokens ($V_t^\tau, P_t^\tau, A_t^\tau$) can freely attend to the state tokens. This asymmetric masking prevents the state pathway from taking shortcuts through noisy future video or action targets during training.

\subsection{Action Encoder and Decoder}
\label{app:action_codec}

For bimanual manipulation, each single-step action is represented as a $14$-dimensional vector comprising the 3D Cartesian translation displacement, 3D axis-angle rotation delta, and 1D gripper openness for both arms. All action dimensions are standardized using training-set statistics prior to tokenization.
The action encoder $E_{\mathrm{act}}$ independently projects each step within the $H = 32$ action chunk into the backbone dimension via a two-layer MLP with a GELU activation, while the action decoder $D_{\mathrm{act}}$ mirrors this structure to map the final-layer action hidden states back to the velocity space:
\begin{equation}
\begin{aligned}
E_{\mathrm{act}} &: \mathbb{R}^{14} \xrightarrow{\text{Linear + GELU}} \mathbb{R}^{3072} \xrightarrow{\text{Linear}} \mathbb{R}^{3072}, \\
D_{\mathrm{act}} &: \mathbb{R}^{3072} \xrightarrow{\text{Linear + GELU}} \mathbb{R}^{3072} \xrightarrow{\text{Linear}} \mathbb{R}^{14}.
\end{aligned}
\end{equation}
Following the flow-matching objective, $D_{\mathrm{act}}$ predicts continuous action flow velocities rather than directly regressing clean actions, with the loss evaluated strictly over valid trajectory steps.

\subsection{Proprioception Encoder and Decoder}
\label{app:proprio_codec}

The proprioceptive state $p_t \in \mathbb{R}^{16}$ concatenates the 3D end-effector position, 4D quaternion orientation, and 1D gripper width across both robot arms. The proprioceptive encoder $E_{\mathrm{prop}}$ and decoder $D_{\mathrm{prop}}$ adopt the same two-layer GELU-activated MLP architecture as the action branch:
\begin{equation}
\begin{aligned}
E_{\mathrm{prop}}: \mathbb{R}^{16} \xrightarrow{\text{MLP}} \mathbb{R}^{3072} \xrightarrow{\text{MLP}} \mathbb{R}^{3072}, \\
D_{\mathrm{prop}}: \mathbb{R}^{3072} \xrightarrow{\text{MLP}} \mathbb{R}^{3072} \xrightarrow{\text{MLP}} \mathbb{R}^{16}.
\end{aligned}
\end{equation}
During denoising, the current state $p_t$ serves as a clean conditioning token, while $D_{\mathrm{prop}}$ predicts the flow velocities for future proprioceptive states.

Crucially, as described in Sec.~3.3, we reuse the clean pre-transformer proprioceptive embedding
\begin{equation}
e_t = E_{\mathrm{prop}}(p_t) \in \mathbb{R}^{3072}
\end{equation}
to modulate both the proprioception-conditioned world summarization queries $\widetilde{Q}_t$ and the spatial query grids $Q_{t,v}^{\Delta\tau}$ of the world state decoder. Extracting $e_t$ prior to joint transformer blocks grounds the auxiliary state modules in the robot's physical kinematics while guaranteeing zero information leakage from noisy future tokens.

\subsection{Query-Based World Token Distillation}
\label{app:world_distillation}

For each retained voxel $q \in \mathcal{M}_t$, we combine its $48$-dimensional visual feature $m_q$ with a 3D positional embedding of its world-space center $x_q \in \mathbb{R}^3$, projecting the sum into a $512$-dimensional reader space:
\begin{equation}
U_t = \bigl\{ g\bigl(m_q + e(x_q)\bigr) \bigr\}_{q \in \mathcal{M}_t} \subset \mathbb{R}^{512}.
\end{equation}
Both the position encoder $e(\cdot)$ and feature projection $g(\cdot)$ are two-layer SiLU-activated MLPs with dimensions $3 \rightarrow 48 \rightarrow 48$ and $48 \rightarrow 512 \rightarrow 512$, respectively.

A set of $N_w = 512$ learnable queries $Q_t^{(0)} = Q_{\mathrm{slot}} \in \mathbb{R}^{512 \times 512}$ retrieves spatial context from $U_t$ through $L = 4$ iterative attention blocks:
\begin{equation}
Q_t^{(l)} = \mathcal{B}_l\bigl(Q_t^{(l-1)}, U_t; \mu_t\bigr), \qquad l = 1, \dots, 4,
\end{equation}
where $\mu_t$ masks out invalid entries (an empty bank contributes zero through cross-attention). Each block $\mathcal{B}_l$ comprises query self-attention, masked cross-attention to $U_t$, and a feed-forward network, using $8$ attention heads and a feed-forward width of $2048$. Pre-normalization and learnable channel-wise residual scales (initialized to $0.1$) stabilize the iterative readout.
The refined queries $Q_t^{(4)}$ are layer-normalized and projected to the backbone dimension to form the spatial state tokens:
\begin{equation}
W_t = g_{\mathrm{out}}\bigl(Q_t^{(4)}\bigr) \in \mathbb{R}^{512 \times 3072}.
\end{equation}
Spatial state tokens are recomputed from $\mathcal{M}_t$ at each decision step rather than propagated through recurrent hidden states. While the stored features $m_q$ are detached from the computation graph, the position encoder $e(\cdot)$, projection $g(\cdot)$, and readout blocks $\{\mathcal{B}_l\}_{l=1}^4$ remain fully trainable.

\subsection{Proprio-Conditioned World Summarization}
\label{app:temporal_summarization}

At each decision step $t$, we modulate $k = 4$ learnable summary queries $Q_{\mathrm{sum}} \in \mathbb{R}^{4 \times 256}$ using the clean pre-transformer proprioceptive embedding $e_t = E_{\mathrm{prop}}(p_t) \in \mathbb{R}^{3072}$:
\begin{equation}
\widetilde{Q}_t = Q_{\mathrm{sum}} + \operatorname{Broadcast}_{4}\bigl(\psi(e_t)\bigr) \in \mathbb{R}^{4 \times 256},
\end{equation}
where $\psi(\cdot)$ applies layer normalization followed by a linear projection ($3072 \rightarrow 256$), and $\operatorname{Broadcast}_{4}$ replicates the projected vector across the $4$ query slots. Concurrently, the spatial state tokens $W_t \in \mathbb{R}^{512 \times 3072}$ are layer-normalized and linearly projected into the $256$-dimensional bottleneck space via $g_w(\cdot)$.
The bottleneck block $\mathcal{B}_{\mathrm{sum}}$ (Eq.~(8)) then distills $W_t$ through a single $8$-head cross-attention layer ($\operatorname{MHA}$), a residual feed-forward network ($\operatorname{FFN}$) with an inner width of $512$, and an output projection $g_{\mathrm{out}}(\cdot)$ back to the backbone dimension:
\begin{align}
Z_t &= \widetilde{Q}_t + \operatorname{MHA}\bigl(\operatorname{LN}(\widetilde{Q}_t), g_w(W_t), g_w(W_t)\bigr), \\
\overline{C}_t &= g_{\mathrm{out}}\bigl(Z_t + \operatorname{FFN}(\operatorname{LN}(Z_t))\bigr) \in \mathbb{R}^{4 \times 3072}.
\end{align}

\subsection{World State Decoder}
\label{app:world_decoder}

The training-only World State Decoder $D_{\mathrm{state}}$ reads jointly from the final-layer temporal and spatial state hidden states, $[H_{T,t}^L; H_{W,t}^L] \in \mathbb{R}^{544 \times 3072}$ (comprising $32$ temporal and $512$ spatial tokens). Layer normalization and a linear projection $g_{\mathrm{dec}}(\cdot)$ first map these combined state representations into a $256$-dimensional decoder space:
\begin{equation}
M_t = g_{\mathrm{dec}}\bigl([H_{T,t}^L; H_{W,t}^L]\bigr) \in \mathbb{R}^{544 \times 256}.
\end{equation}
To construct the spatial query grid $Q_{t,v}^{\Delta\tau} \in \mathbb{R}^{M \times 256}$ (Eq.~(11)), each query at temporal offset $\Delta\tau$, camera view $v$, and 2D grid cell $p \in \{1, \dots, M\}$ is formed via broadcast addition of five $256$-dimensional embeddings:
\begin{equation}
\begin{aligned}
Q_{t,v,p}^{\Delta\tau} ={}& e_{\mathrm{time}}(\Delta\tau) + e_{\mathrm{view}}(v) + e_{\mathrm{grid}}(p) \\
&+ e_{\mathrm{cam}}(c_{t,v}) + e_{\mathrm{state}}(e_t),
\end{aligned}
\end{equation}
where $c_{t,v} \in \mathbb{R}^{25}$ concatenates normalized current-step camera intrinsics and extrinsics, $e_t = E_{\mathrm{prop}}(p_t)$ is the clean pre-transformer proprioceptive embedding, and $\Delta\tau$ is scaled by $32$ before entering the time MLP $e_{\mathrm{time}}(\cdot)$.

We supervise current and near-future horizons at $\Delta\tau \in \{0, 8\}$ source frames across $V = 3$ camera views on an $M = 8 \times 10 = 80$ coarse spatial grid, totaling $2 \times 3 \times 80 = 480$ queries. Target latents are extracted independently per view and time step from the frozen VAE encoder:
\begin{equation}
F_{t+\Delta\tau,v}^* = \operatorname{AdaptiveAvgPool}_{8 \times 10}\bigl(E_{\mathrm{VAE}}(I_{t+\Delta\tau}^v)\bigr),
\end{equation}
downsampling each $16 \times 20$ feature map to $8 \times 10$ without mixing channels, views, or frames.

The decoder $D_{\mathrm{state}}$ stacks $4$ attention blocks (each comprising $8$-head query self-attention, cross-attention to $M_t$, and a feed-forward network of width $1024$), followed by a layer-normalized linear head ($256 \rightarrow 48$) to predict $\hat{F}_{t+\Delta\tau,v}$. In the joint training objective (Eq.~(12)), the cosine distance loss $\mathcal{L}_{\mathrm{world}}$ (Eq.~(13)) is averaged equally across both horizons ($\Delta\tau \in \{0, 8\}$).

\subsection{Position-Compatible State Integration}
The added state tokens carry spatial and temporal information through explicit coordinate and age embeddings. We therefore apply identity rotary transforms to these tokens while preserving the original positional assignments:
\begin{equation}
\mathcal R_t=
[I_{|T_t|+N_w};\mathcal R_V;\mathcal R_P;\mathcal R_A].
\end{equation}
Here, $\mathcal R_V$, $\mathcal R_P$, and $\mathcal R_A$ are inherited without shifting their position indices. This design preserves the pretrained positional structure and attention parameter shapes while allowing the backbone to learn interactions with the added state context.
Invalid spatial entries and padded temporal tokens are masked. All valid historical summaries are available at the current decision; causal availability is enforced when the state is constructed and cached. 
Together, spatial readout, episodic compression, and sequence integration equip the WAM with a persistent spatiotemporal context beyond its immediate observation window.

  \subsection{Hyperparameter Summary}
  \label{app:hyperparameters}

  Table~\ref{tab:architecture_hyperparameters} summarizes the architecture settings. The temporal rows describe the temporal extension, while Table~\ref{tab:training_hyperparameters} reports the default  training configuration. 

\begin{table}[t]
  \centering
  \small
  \setlength{\tabcolsep}{3pt}

  \begin{minipage}[t]{0.48\linewidth}
    \vspace{0pt}
    \centering
    \resizebox{\linewidth}{!}{%
      \begin{tabular}{@{}lr@{}}
        \toprule
        Parameter & Value \\
        \midrule
        Backbone layers / width / heads & 30 / 3072 / 24 \\
        Backbone FFN width & 14336 \\
        VAE feature channels & 48 \\
        Camera views & 3 \\
        Image resolution & $256\times320$ \\
        Action / proprioception dimension & 14 / 16 \\
        \midrule
        Voxel size & $0.02$\,m \\
        Maximum spatial bank entries & 4048 \\
        Spatial feature EMA coefficient & 0.5 \\
        World tokens & 512 \\
        Spatial reader layers / width / heads & 4 / 512 / 8 \\
        Spatial reader FFN width & 2048 \\
        \midrule
        Summary tokens per decision & 4 \\
        Summarizer width / heads & 256 / 8 \\
        Summarizer FFN width & 512 \\
        Recent states, including current & 4 \\
        Older historical states & 4 \\
        Allocated temporal tokens & 32 \\
        Historical selection & Anchored diversity \\
        \midrule
        World decoder layers / width / heads & 4 / 256 / 8 \\
        World decoder FFN width & 1024 \\
        Prediction grid per view & $8\times10$ \\
        Prediction offsets, source frames & $\{0,8\}$ \\
        Total decoder queries & 480 \\
        Auxiliary loss weight & 0.05 \\
        \bottomrule
      \end{tabular}%
    }\par
    \vspace{1mm}
    \caption{Architecture hyperparameters.}
    \label{tab:architecture_hyperparameters}
  \end{minipage}\hfill
  \begin{minipage}[t]{0.47\linewidth}
    \vspace{0pt}
    \centering
    \resizebox{\linewidth}{!}{%
      \begin{tabular}{@{}lr@{}}
        \toprule
        Parameter & Value \\
        \midrule
        GPUs & 8 \\
        Distributed strategy & DeepSpeed \\
        Precision & Mixed bfloat16 \\
        Optimizer & AdamW \\
        Peak learning rate & $10^{-5}$ \\
        Weight decay & 0.01 \\
        Learning-rate schedule & Cosine with warmup \\
        Warmup steps & 400 \\
        Optimization steps & 40,000 \\
        Per-GPU microbatch size & 2 \\
        Gradient accumulation & 8 \\
        Effective global batch size & 128 \\
        Gradient clipping norm & 1.0 \\
        Random seed & 42 \\
        \midrule
        RGB frames per clip & 9 \\
        RGB sampling interval & 4 source frames \\
        Action chunk length & 32 \\
        Fixed training group size & 4 \\
        Text dropout probability & 0.1 \\
        Clean-action sampling probability & 0.5 \\
        \bottomrule
      \end{tabular}%
    }\par
    \vspace{1mm}
    \caption{Training configuration.}
    \label{tab:training_hyperparameters}
  \end{minipage}
\end{table}

\section{Additional Training Details}
\label{app:training}

\subsection{Grouped Sequential Sampling}
\label{app:grouped_sampling}

Training trajectories consist of multi-view RGB-D streams paired with language instructions $\ell$, proprioceptive states $p_t$, action chunks $a_{t:t+H-1}$, camera intrinsics $K^v$ and extrinsics $T_{c\rightarrow w,t}^v$, and step-wise validity masks. Each training clip comprises $9$ visual frames sampled at a stride of $4$ source frames (spanning an action horizon of $H = 32$ steps). To train the persistent state mechanisms without the prohibitive latency of unrolling full episodes sequentially, for RoboTwin~2.0, we organize four consecutive clips from the same episode into a training group.
Specifically, a complete four-clip group starting at frame index $0$ spans the following source-frame indices:
\begin{equation}
\begin{aligned}
\mathcal{C}_1 &= (0, 4, \dots, 32), & \mathcal{C}_2 &= (32, 36, \dots, 64), \\
\mathcal{C}_3 &= (64, 68, \dots, 96), & \mathcal{C}_4 &= (96, 100, \dots, 128),
\end{aligned}
\end{equation}
where adjacent clips share their boundary frame to ensure continuous state transitions (trailing groups at the end of an episode may contain fewer than four clips).

During distributed training, our sampler shuffles groups globally across the dataset to preserve batch diversity, while strictly maintaining the chronological order of clips $\{\mathcal{C}_1, \mathcal{C}_2, \mathcal{C}_3, \mathcal{C}_4\}$ within each group. Crucially, successive clips from the same group are assigned to the same per-GPU batch slot across consecutive forward passes. Both the persistent spatial bank $\mathcal{M}_t$ and the episodic memory $\mathcal{H}_t$ are carried over across clips within a group and reset at group boundaries. This grouped sequential schedule exposes the policy and the World State Decoder to multi-step spatial consolidation, visibility-guided revision, and episodic summarization during training while maintaining high training throughput.

\subsection{Full-Episode Sampling}
For RMBench and our real-world long-horizon tasks, we treat each full episode as a single training group. We process its clips in chronological order and carry both the spatial bank $\mathcal{M}_t$ and the episodic memory $\mathcal{H}_t$ across successive forward passes, resetting them only at episode boundaries. Once the recent buffer reaches its capacity of $K_r=4$ snapshots, each new snapshot moves the oldest recent snapshot into the historical candidate pool. This allows later decisions within the same training episode to use both recent observations and selected states from earlier task stages.

\subsection{Detailed Loss Function}
\label{app:loss_function}

\ptitle{Conditional Flow-Matching Objectives.}
Following the joint training objective in Eq.~(12), future visual latents, actions, and proprioceptive states are optimized via conditional flow matching. For each modality $m \in \{\mathrm{video}, \mathrm{action}, \mathrm{prop}\}$, let $x_{1,m}$ denote the clean target token sequence and $x_{0,m} \sim \mathcal{N}(0, I)$ denote Gaussian noise. Given a flow-matching timestep $\tau_m \in [0, 1]$, we construct the linearly interpolated noisy input and target velocity:
\begin{equation}
x_{\tau_m, m} = (1 - \tau_m) x_{0,m} + \tau_m x_{1,m}, \qquad u_m = x_{1,m} - x_{0,m}.
\end{equation}
Conditioned on the persistent spatiotemporal tokens $(T_t, W_t)$, language instruction $\ell$, and noise-free current-step observations (current visual latent $z_t$ and current proprioception $p_t$), the model predicts the modality-specific flow velocity $\hat{v}_m(S_t^\tau, \ell, \tau)$. The flow-matching loss for modality $m$ minimizes the masked mean squared error over valid trajectory steps:
\begin{equation}
\mathcal{L}_m = \mathbb{E}_{\tau_m, x_{0,m}, x_{1,m}} \Bigl[ \bigl\| \omega_m \odot \bigl(\hat{v}_m(S_t^\tau, \ell, \tau) - u_m\bigr) \bigr\|_2^2 \Bigr],
\end{equation}
where $\omega_m$ is a binary validity mask that excludes padded frames or out-of-bound steps at episode boundaries, and $\odot$ denotes element-wise multiplication.

\ptitle{Foresight-Guided World State Objective.}
To ground the persistent state representations in both 3D geometry and forward scene dynamics, the training-only World State Decoder $D_{\mathrm{state}}$ predicts multi-view coarse VAE latents $\hat{F}_{\tau, v} \in \mathbb{R}^{M \times 48}$ at current ($\Delta\tau = 0$) and near-future ($\Delta\tau = 8$) source-frame offsets ($\tau = t + \Delta\tau$) across $V = 3$ camera views and $M = 80$ spatial grid cells (Eq.~(11)). Let $F_{\tau, v}^* = \operatorname{sg}\bigl[\operatorname{AvgPool}(E_{\mathrm{VAE}}(I_{\tau}^v))\bigr]$ denote the $8 \times 10$ pooled stop-gradient target features. The cosine alignment loss at horizon offset $\Delta\tau \in \{0, 8\}$ is computed as:
\begin{equation}
\begin{aligned}
\mathcal{L}_{\mathrm{cos}}^{(\Delta\tau)} &= \frac{1}{V_{\mathrm{val}} M_{\mathrm{val}}} \sum_{v=1}^{V} \sum_{p=1}^{M} \omega_{\tau, v, p} \, d_{\mathrm{cos}}\bigl(\hat{F}_{\tau, v, p}, F_{\tau, v, p}^*\bigr), \\
d_{\mathrm{cos}}(\hat{f}, f^*) &= 1 - \frac{\hat{f}^\top f^*}{\|\hat{f}\|_2 \|f^*\|_2 + \epsilon},
\end{aligned}
\end{equation}
where $\omega_{\tau, v, p} \in \{0, 1\}$ masks out padded future frames and zero-norm target cells, $V_{\mathrm{val}}$ and $M_{\mathrm{val}}$ denote the counts of valid views and grid cells, and $\epsilon = 10^{-8}$ ensures numerical stability. Averaging equally across both horizons yields the auxiliary world-state loss:
\begin{equation}
\mathcal{L}_{\mathrm{world}} = \frac{1}{2} \mathcal{L}_{\mathrm{cos}}^{(0)} + \frac{1}{2} \mathcal{L}_{\mathrm{cos}}^{(8)}.
\end{equation}

\ptitle{Total Training Objective.}
Combining the three generative flow-matching losses with the foresight-guided latent alignment loss gives the overall objective (Eq.~(12)):
\begin{equation}
\mathcal{L} = \lambda_1 \mathcal{L}_{\mathrm{video}} + \lambda_2 \mathcal{L}_{\mathrm{action}} + \lambda_3 \mathcal{L}_{\mathrm{prop}} + \lambda_4 \mathcal{L}_{\mathrm{world}},
\end{equation}
with loss weights fixed throughout training to $\lambda_1 = \lambda_2 = \lambda_3 = 1.0$ and $\lambda_4 = 0.05$.

\section{Additional Experimental Results}
\label{app:experiments}

\subsection{Baseline Details}
\label{app:baselines}

We compare \method{} against representative visuomotor policies, vision-language-action (VLA) models, world-action models (WAMs), and memory-augmented manipulation baselines across RoboTwin~2.0, RMBench, and real-world evaluations:

\begin{itemize}[leftmargin=*,nosep]
\item \textbf{DP}~\cite{chi2025diffusion} and \textbf{ACT}~\cite{zhao2023learning} are representative reactive visuomotor policies based on conditional action diffusion and action-chunking transformers, respectively. Both map immediate visual and proprioceptive inputs directly to continuous action sequences without generative world priors or historical memory. We include them on RMBench to establish the performance floor of standard reactive architectures on memory-dependent tasks.

\item \textbf{$\pi_{0.5}$}~\cite{intelligence2025pi_} is a generalist VLA foundation model that transfers semantic knowledge from a pretrained vision-language backbone to robot control via a flow-matching action expert. It generates continuous action chunks directly from current visual-language inputs at high frequency. We include it as a strong reactive VLA baseline that lacks explicit future world modeling and persistent spatiotemporal state beyond the immediate observation window.

\item \textbf{X-VLA}~\cite{zheng2026x} addresses cross-embodiment heterogeneity through learnable soft prompts within a flow-matching transformer architecture, facilitating scalable policy learning across diverse robot platforms. This baseline evaluates whether embodiment-aware semantic prompting and direct action prediction can handle partial observability without maintaining a persistent 3D world representation.

\item \textbf{Motus}~\cite{bi2026motus} is a unified latent-action world model built on a Mixture-of-Transformers (MoT) architecture that bridges visual dynamics and control via optical-flow-derived latent actions. While it leverages video pretraining to capture short-term motion priors, it relies solely on transient visual context without accumulating a revisable 3D spatial state or long-horizon episodic history.

\item \textbf{GigaWorld-Policy}~\cite{ni2026gigaworld} is an action-centered world-action model that learns joint pixel--action dynamics using a causal attention design to accelerate action inference while retaining auxiliary video supervision during training. We include it to compare against a WAM that benefits from video co-training on immediate observations but does not maintain persistent state tokens across decision steps.

\item \textbf{Fast-WAM}~\cite{yuan2026fast} couples video prediction with action learning during training to instill world dynamics into the representation, while bypassing explicit future-video imagination at test time for real-time control. It serves to isolate the benefit of video-pretrained representations when operating strictly within a transient observation window without persistent spatial or temporal state banks.

\item \textbf{FlowWAM}~\cite{chen2026flowwam} represents actions and visual dynamics through dense optical-flow prediction within a world-action framework, providing strong 2D motion guidance for bimanual manipulation. We include it as the strongest instantaneous WAM baseline on RoboTwin~2.0: although dense flow captures fine-grained local motion, it operates in 2D image space and lacks a consolidated 3D spatial bank or episodic memory to recover occluded geometry and overwritten configurations.

\item \textbf{X-WAM}~\cite{guo2026unified} is our direct backbone predecessor—a unified 4D world-action model that jointly predicts multi-view RGB-D videos and actions from a pretrained video diffusion prior using asynchronous denoising. While X-WAM incorporates instantaneous 2.5D depth modeling, its representation is reset at every decision step. Comparing against X-WAM directly isolates the gains of equipping a 4D WAM with persistent spatiotemporal state modeling and foresight-guided latent alignment.

\item \textbf{LingBot-VA}~\cite{li2026causal} formulates robot control through causal world modeling, coupling autoregressive visual state transitions with action generation across sequential steps. We include it on RMBench to compare against a causal sequence-modeling approach that tracks temporal progression implicitly without explicit 3D voxel consolidation or dual-timescale state summarization.

\item \textbf{Mem-0}~\cite{chen2026rmbench} and \textbf{Mem4Act}~\cite{zhang2026mem4act} are memory-augmented manipulation policies designed to retain historical observations or learned latent memory slots across long-horizon rollouts. We compare against them on RMBench to evaluate our dual-timescale, proprioception-conditioned world summaries against 2D feature caching and unconstrained latent memory mechanisms that lack explicit 3D geometric grounding.

\item \textbf{DiM-WAM}~\cite{wang2026dim} augments world-action modeling with a diverse historical event memory to preserve past visual context for memory-intensive manipulation. It represents the closest memory-based WAM competitor to \method{} on RMBench; however, it caches historical visual events without consolidating multi-view observations into a revisable 3D spatial bank or enforcing foresight-guided 3D latent alignment.
\end{itemize}

\subsection{Additional Simulation Details}
\label{app:simulation}

\ptitle{RoboTwin~2.0.}
RoboTwin~2.0~\cite{chen2025robotwin} is a large-scale bimanual manipulation benchmark comprising $50$ diverse tabletop tasks ranging from articulated object manipulation and tool use to precise dual-arm coordination (e.g., \textit{Handover Mic}, \textit{Hanging Mug}, \textit{Move Can Pot}, and \textit{Scan Object}). For each task, the simulation environment provides synchronized RGB-D streams from $V = 3$ cameras (one static head camera and two ego-centric wrist cameras) resized to $256 \times 320$, along with ground-truth camera intrinsics, extrinsics, and $16$-D bimanual proprioceptive states. We train a single multi-task \method{} policy jointly across all $50$ tasks for $40\text{k}$ optimization steps using $27{,}500$ expert demonstrations ($550$ trajectories per task).
Following the official benchmark protocol, we evaluate the final checkpoint under two distinct settings over $100$ rollouts per task ($5{,}000$ evaluation episodes in total per setting):
\begin{itemize}[leftmargin=*,nosep]
\item \textbf{Clean Setting:} Object geometries, table textures, lighting conditions, and camera viewpoints match the canonical training distribution, isolating the policy's core bimanual manipulation precision and spatial coordination.
\item \textbf{Random Setting:} Strong domain randomization is applied at test time, including unseen table and background textures, randomized directional and ambient lighting, distractor objects, and broader initial object pose distributions, assessing visual and geometric generalization.
\end{itemize}
For the intermittent observation evaluations in Sec.~4.5, models are trained on the 50-task Clean-only subset ($5{,}000$ demonstrations) and evaluated under the Clean setting on ten representative tasks (\textit{Adjust Bottle}, \textit{Grab Roller}, \textit{Hanging Mug}, \textit{Move Stapler Pad}, \textit{Open Microwave}, \textit{Press Stapler}, \textit{Scan Object}, \textit{Stack Blocks Two}, \textit{Stamp Seal}, and \textit{Turn Switch}). We evaluate zero-shot robustness to head-camera outages, single-wrist-camera outages, and all-view blackouts. Following two fully observed initial steps, affected views are either masked once for $L \in \{1, 2, 4\}$ consecutive decision steps or disabled recurrently for $B = 2$ consecutive steps every $P = 6$ decision steps. We exclude masked RGB-D views from spatial updates and evaluate all models without retraining on degraded inputs.

\ptitle{RMBench.}
RMBench~\cite{chen2026rmbench} is a memory-dependent manipulation benchmark specifically designed to evaluate a policy's ability to retain and reason over historical observations beyond the current visual frame. Unlike standard tabletop tasks where instantaneous observations suffice for reactive control, RMBench tasks intentionally introduce temporal information bottlenecks—such as targets being covered, swapped, or requiring action conditioned on earlier visual cues or past trial outcomes. The benchmark spans nine manipulation tasks categorized into two task-memory complexity levels (TMC):
\begin{itemize}[leftmargin=*,nosep]
\item \textbf{$\mathcal{M}(1)$ Tasks (Single-Step Historical Dependency):} Includes \textit{Observe and Pick Up}, \textit{Rearrange Blocks}, \textit{Put Back Block}, \textit{Swap Blocks}, and \textit{Swap T}. In these tasks, critical spatial or semantic evidence (e.g., initial target locations or revealed block identities) is observable only during an early phase of the episode and subsequently becomes occluded or altered, requiring the policy to anchor decisions on a specific prior state configuration.
\item \textbf{$\mathcal{M}(n)$ Tasks (Multi-Step Sequential Dependency):} Includes \textit{Battery Try}, \textit{Blocks Ranking Try}, \textit{Cover Blocks}, and \textit{Press Button}. These tasks require tracking a sequence of multiple historical events and interaction outcomes over extended horizons (e.g., remembering which containers or buttons have already been tested or sequentially ranking multiple blocks).
\end{itemize}
Following the standard RMBench protocol~\cite{chen2026rmbench, wang2026dim}, we train \method{} using $50$ expert demonstrations per task and evaluate each task over $100$ rollouts with randomized initial configurations. 




\begin{figure}[t]
\centering
\includegraphics[width=0.65\linewidth]{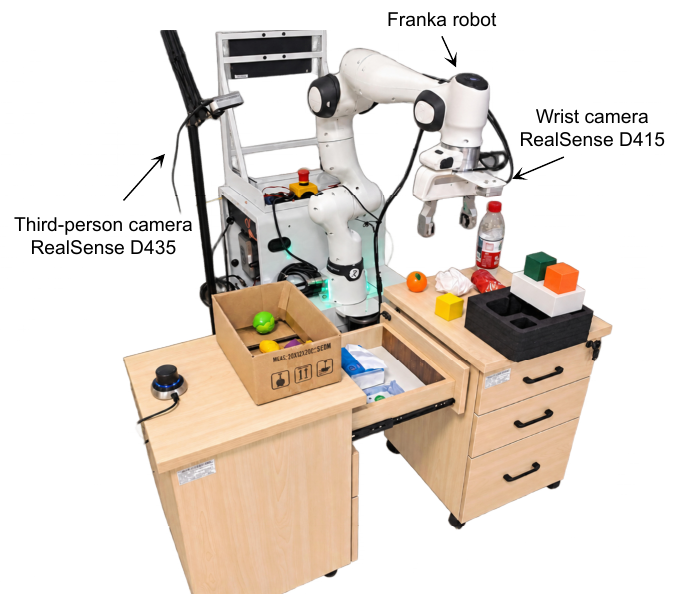}
\vspace{1mm}
\caption{\textbf{Robot configuration and scene setup.}}
\label{fig:robot}
\end{figure}

\subsection{Additional Real-world Settings}
\label{app:realworld}

\ptitle{Hardware Setup.}
All real-world evaluations are conducted using a single 7-DoF Franka robotic manipulator equipped with $V = 2$ synchronized RGB-D cameras: one ego-centric Intel RealSense camera mounted on the wrist and one static third-person camera providing a global view of the workspace. Both camera streams are calibrated with respect to the robot base frame and resized to $256 \times 320$ to provide visual observations. The physical workspace features an unstructured tabletop environment populated with articulated containers (e.g., cabinets and sliding drawers), occluding obstacles, and everyday objects to support long-horizon manipulation. All sensor streams, single-arm proprioceptive states, and action chunks are synchronized and executed through the Robot Operating System (ROS) for real-time closed-loop control. The detailed visualization of our real-world robotic platform is depicted in Figure~\ref{fig:robot}.

\ptitle{Task Design.}
We construct a real-world benchmark of $4$ long-horizon tasks to evaluate persistent spatiotemporal state modeling and resistance to historical forgetting: (1) \emph{Pick Up Twice} requires picking up and releasing a cube twice so that the scene returns to visually identical states between attempts, testing episodic tracking of action counts without premature stopping or looping; (2) \emph{Move Cubes Across Desk} involves cross-table relocation under large wrist-camera viewpoint shifts and temporary target invisibility, stressing 3D spatial persistence when objects leave the view; (3) \emph{Clean Desk} demands sequentially clearing multiple objects over extended horizons without losing track of task progress; and (4) \emph{Stack Three Cubes} requires manipulating objects in a strict pre-specified sequence, relying on historical summaries to disambiguate completed sub-goals. All methods are evaluated over $50$ trials per task under identical hardware configurations.

\ptitle{Evaluation Protocol.}
For real-world evaluation, we measure performance on each task over $50$ independent trials with randomized initial object poses and spatial layouts. A rollout is counted as successful only if the robot completes all required sub-goals in sequence and reaches the target state within a fixed step budget. This long-horizon protocol explicitly stresses resilience to partial observability and multi-stage temporal dependencies, requiring the policy to handle large viewpoint shifts and temporary object invisibility. For a fair comparison, all evaluated methods (including $\pi_{0.5}$ and X-WAM) are deployed in the same physical workspace under matched initial configurations.

\subsection{Additional RoboTwin 2.0 Results}
\label{app:robotwin}
Table~\ref{tab:robotwin-full} reports the complete per-task success rates across all $50$ RoboTwin~2.0 manipulation tasks under both \emph{Clean} and \emph{Random} scene settings. Overall, \method{} achieves the highest average success rate under both protocols, reaching $93.62\%$ (\emph{Clean}) and $93.12\%$ (\emph{Random}). It outperforms the strongest pretrained world-action-model baseline FlowWAM~\cite{chen2026flowwam} by $+0.68$~pp (\emph{Clean}) and $+0.98$~pp (\emph{Random}), surpasses Fast-WAM~\cite{yuan2026fast} by $+1.74$~pp and $+1.34$~pp, and improves over the reactive 4D baseline X-WAM~\cite{guo2026unified} by $+3.86$~pp and $+2.44$~pp, respectively. Notably, \method{} exhibits a smaller degradation from \emph{Clean} to \emph{Random} ($-0.50$~pp vs.\ $-0.80$~pp for FlowWAM and $-1.64$~pp for Motus~\cite{bi2026motus}), indicating stronger robustness to background, lighting, and clutter randomization.

At the per-task level, \method{} achieves the best or tied-best performance on $24/50$ \emph{Clean} and $23/50$ \emph{Random} tasks, reaching $100\%$ under both settings on $8$ tasks (e.g., \textit{Handover Mic}, \textit{Lift Pot}, and \textit{Pick Dual Bottles}). Compared with FlowWAM, it yields consistent gains on spatially demanding tasks such as \textit{Hanging Mug} ($68\%/71\%$ vs.\ $65\%/68\%$), \textit{Scan Object} ($94\%/95\%$ vs.\ $92\%/94\%$), and \textit{Pick Diverse Bottles} ($92\%/93\%$ vs.\ $90\%/91\%$), while mitigating randomization drops on \textit{Click Bell} ($93\%$ vs.\ $85\%$) and \textit{Place Can Basket} ($61\%$ vs.\ $56\%$). Although tight-tolerance and articulated tasks remain the main bottlenecks across WAM methods, persistent 3D state conditioning enables \method{} to deliver steady gains across both \emph{Clean} and \emph{Random} evaluations.

\begin{table}[t]
  \centering
  \footnotesize
  \setlength{\tabcolsep}{3pt}

  \begin{minipage}[t]{0.47\linewidth}
    \vspace{0pt}
    \centering
    \resizebox{\linewidth}{!}{%
      \begin{tabular}{@{}lccc@{}}
        \toprule
        Blackout ($k/16$) & X-WAM~\cite{guo2026unified}
          & \textbf{\method{}} & Gain (pp) \\
        \midrule
        $0/16$ (0\%)     & 73.9 & \textbf{74.9} & $+1.0$  \\
        \midrule
        $2/16$ (12.5\%)  & 53.8 & \textbf{63.1} & $+9.3$  \\
        $4/16$ (25\%)    & 45.4 & \textbf{58.3} & $+12.9$ \\
        $6/16$ (37.5\%)  & 35.5 & \textbf{52.4} & $+16.9$ \\
        $8/16$ (50\%)    & 20.3 & \textbf{44.6} & $+24.3$ \\
        $10/16$ (62.5\%) & 13.0 & \textbf{36.8} & $+23.8$ \\
        $12/16$ (75\%)   & 6.5  & \textbf{28.5} & $+22.0$ \\
        \bottomrule
      \end{tabular}%
    }\par
    \vspace{1mm}
    \caption{\textbf{Recurring all-view blackout sweep ($k$ per $16$
      decision steps) on RoboTwin~2.0.} We report average success rates
      (\%) across the 10 representative tasks over $100$ trials per task,
      alongside percentage-point (pp) gains over X-WAM.}
    \label{tab:app_duration_sweep}
  \end{minipage}\hfill%
  \begin{minipage}[t]{0.48\linewidth}
    \vspace{0pt}
    \centering
    \resizebox{\linewidth}{!}{%
      \begin{tabular}{@{}ccccc@{}}
        \toprule
        $B$ & $P$ & Duty Cycle (\%) & X-WAM~\cite{guo2026unified}
          & \textbf{\method{}} \\
        \midrule
        \rowcolor{oursblue!9}
        \multicolumn{5}{@{}l@{}}{%
          \textit{Iso-Duty-Cycle Scaling ($B/P = 33.3\%$)}} \\
        \addlinespace[2pt]
        1 & 3  & 33.3 & 53.3 & \textbf{59.7} \\
        2 & 6  & 33.3 & 53.2 & \textbf{58.1} \\
        4 & 12 & 33.3 & 43.0 & \textbf{55.1} \\
        \midrule
        \rowcolor{oursblue!9}
        \multicolumn{5}{@{}l@{}}{%
          \textit{Duty-Cycle Sweep (Fixed Blackout Length $B = 2$)}} \\
        \addlinespace[2pt]
        2 & 10 & 20.0 & 54.1 & \textbf{60.0} \\
        2 & 6  & 33.3 & 53.2 & \textbf{58.1} \\
        2 & 4  & 50.0 & 46.3 & \textbf{56.6} \\
        \bottomrule
      \end{tabular}%
    }\par
    \vspace{1mm}
    \caption{\textbf{Recurring all-view blackout analysis varying blackout
      length $B$ and period $P$.} We report the blackout duty cycle
      ($B/P$) alongside average success rates (\%).}
    \label{tab:app_frequency}
  \end{minipage}
\end{table}

\subsection{More Results on Intermittent Observations}
\label{app:intermittent}

To thoroughly characterize how \method{} leverages persistent 3D spatial state ($\mathcal{M}_t$) and dual-timescale episodic memory ($\mathcal{H}_t$) when visual streams are degraded or absent, we expand the intermittent-observation evaluations from Sec.~\ref{sec:Intermittent} along three complementary axes: extended contiguous blackout horizons, recurrence frequency versus blackout duration and per-task performance breakdowns.

\ptitle{Recurring All-View Blackout Sweep.}
We evaluate robustness under recurring all-view blackouts by masking all visual inputs for $k \in \{0, 2, 4, 6, 8, 10, 12\}$ out of every $16$ decision steps (corresponding to blackout duty cycles from $0\%$ to $75\%$), while holding the evaluation tasks and random seeds identical across methods. At high duty cycles ($k \ge 8$, i.e., $\ge 50\%$ visual dropout), the policy must repeatedly execute extended manipulation segments open-loop with respect to visual observations, relying primarily on proprioceptive feedback and previously consolidated world states between brief visual refreshes.

As shown in Table~\ref{tab:app_duration_sweep}, while \method{} and the reactive 4D baseline X-WAM~\cite{guo2026unified} perform comparably without interruption ($74.9\%$ vs.\ $73.9\%$, $+1.0$~pp), their performance gap widens markedly as the blackout duty cycle increases. Specifically, \method{}'s advantage grows from $+9.3$~pp at $2/16$ ($63.1\%$ vs.\ $53.8\%$) and $+12.9$~pp at $4/16$ ($58.3\%$ vs.\ $45.4\%$) to a peak margin of $+24.3$~pp at $8/16$ ($44.6\%$ vs.\ $20.3\%$). Even under severe $75\%$ visual dropout ($12/16$), \method{} retains a $28.5\%$ success rate whereas X-WAM collapses to $6.5\%$ ($+22.0$~pp, over $4\times$ higher). Because X-WAM reconstructs its spatial representation from instantaneous observations at each decision step, frequent black frames rapidly erode its 3D grounding. In contrast, \method{} masks out invalid depth measurements during blackouts and continues querying the preserved 3D voxel bank $\mathcal{M}_t$ alongside proprioception-conditioned episodic summaries $\mathcal{H}_t$, enabling graceful degradation across high-duty-cycle blind execution intervals.

\ptitle{Recurrence Frequency vs.\ Contiguous Duration.}
To disentangle the impact of prolonged contiguous blind intervals from frequent short interruptions, we parameterize recurring all-view blackouts by blackout length $B$ and recurrence period $P$ (both in decision steps) across two controlled sweeps in Table~\ref{tab:app_frequency}:
\begin{enumerate}[leftmargin=*,nosep]
  \item \textbf{Iso-duty-cycle scaling:} We vary $(B, P) \in \{(1, 3), (2, 6), (4, 12)\}$ at a fixed $33.3\%$ duty cycle ($B / P = 1/3$) to isolate sensitivity to longer contiguous blackouts versus frequent fragmented outages under the same total missing-observation budget.
  \item \textbf{Duty-cycle sweep:} We fix $B = 2$ and vary $P \in \{10, 6, 4\}$, corresponding to blackout duty cycles of $20.0\%$, $33.3\%$, and $50.0\%$, respectively, to measure robustness as visual refresh intervals become increasingly scarce.
\end{enumerate}
Across all six schedules, \method{} consistently outperforms X-WAM~\cite{guo2026unified} by $+4.9$ to $+12.1$~pp. Under iso-duty-cycle scaling ($33.3\%$), extending the contiguous blackout from $B=1$ to $B=4$ causes X-WAM to drop sharply by $10.3$~pp ($53.3\%$ to $43.0\%$), whereas \method{} degrades by only $4.6$~pp ($59.7\%$ to $55.1\%$), widening its margin from $+6.4$~pp to $+12.1$~pp. Similarly, in the duty-cycle sweep ($B=2$), raising the blackout ratio from $20.0\%$ to $50.0\%$ reduces X-WAM by $7.8$~pp ($54.1\%$ to $46.3\%$), while \method{} degrades by less than half as much ($-3.4$~pp, $60.0\%$ to $56.6\%$), expanding its lead from $+5.9$~pp to $+10.3$~pp. Whenever valid frames briefly reappear between outages, \method{} immediately reconciles newly observed surfaces into $\mathcal{M}_t$ via visibility-guided revision and appends an updated summary to $\mathcal{H}_t$, bridging both extended blind gaps and high-frequency visual dropouts.

\begin{table*}[t]
    \centering
    \scriptsize
    \setlength{\tabcolsep}{3.5pt}
    \resizebox{\textwidth}{!}{%
    \begin{tabular}{@{}l *{10}{c} c@{}}
      \toprule
      Method
        & \makecell[c]{Adjust\\Bottle}
        & \makecell[c]{Grab\\Roller}
        & \makecell[c]{Hanging\\Mug}
        & \makecell[c]{Move\\Stapler Pad}
        & \makecell[c]{Open\\Microwave}
        & \makecell[c]{Press\\Stapler}
        & \makecell[c]{Scan\\Object}
        & \makecell[c]{Stack Blocks\\Two}
        & \makecell[c]{Stamp\\Seal}
        & \makecell[c]{Turn\\Switch}
        & Avg. \\
      \midrule

      \rowcolor{oursblue!9}
      \multicolumn{12}{@{}l}{\textit{Uninterrupted Observations}} \\
      \quad X-WAM~\cite{guo2026unified}
        & \textbf{100.0}
        & 99.0
        & 25.0
        & \textbf{51.0}
        & \textbf{68.0}
        & 91.0
        & 65.0
        & \textbf{100.0}
        & \textbf{81.0}
        & 59.0
        & 73.9 \\
      \rowcolor{oursblue!15}
      \quad \textbf{\method{} (Ours)}
        & \textbf{100.0}
        & \textbf{100.0}
        & \textbf{31.0}
        & 49.0
        & 67.0
        & \textbf{94.0}
        & \textbf{72.0}
        & 99.0
        & 77.0
        & \textbf{60.0}
        & \textbf{74.9} \\
      \midrule

      \rowcolor{oursblue!9}
      \multicolumn{12}{@{}l}{\textit{All-View Blackout ($L=1$)}} \\
      \quad X-WAM~\cite{guo2026unified}
        & 97.0
        & 88.0
        & 19.0
        & 38.0
        & \textbf{40.0}
        & 90.0
        & 49.0
        & 95.0
        & 61.0
        & \textbf{59.0}
        & 63.6 \\
      \rowcolor{oursblue!15}
      \quad \textbf{\method{} (Ours)}
        & \textbf{98.0}
        & \textbf{99.0}
        & \textbf{25.0}
        & \textbf{46.0}
        & \textbf{40.0}
        & \textbf{91.0}
        & \textbf{74.0}
        & \textbf{99.0}
        & \textbf{71.0}
        & 57.0
        & \textbf{70.0} \\
      \midrule

      \rowcolor{oursblue!9}
      \multicolumn{12}{@{}l}{\textit{All-View Blackout ($L=2$)}} \\
      \quad X-WAM~\cite{guo2026unified}
        & 97.0
        & 77.0
        & 8.0
        & 23.0
        & 29.0
        & \textbf{87.0}
        & 28.0
        & 91.0
        & 47.0
        & \textbf{63.0}
        & 55.0 \\
      \rowcolor{oursblue!15}
      \quad \textbf{\method{} (Ours)}
        & \textbf{100.0}
        & \textbf{95.0}
        & \textbf{22.0}
        & \textbf{38.0}
        & \textbf{30.0}
        & 82.0
        & \textbf{58.0}
        & \textbf{98.0}
        & \textbf{62.0}
        & 58.0
        & \textbf{64.3} \\
      \midrule

      \rowcolor{oursblue!9}
      \multicolumn{12}{@{}l}{\textit{All-View Blackout ($L=4$)}} \\
      \quad X-WAM~\cite{guo2026unified}
        & 92.0
        & 68.0
        & 7.0
        & 11.0
        & \textbf{21.0}
        & 75.0
        & 34.0
        & 79.0
        & 27.0
        & \textbf{62.0}
        & 47.6 \\
      \rowcolor{oursblue!15}
      \quad \textbf{\method{} (Ours)}
        & \textbf{99.0}
        & \textbf{82.0}
        & \textbf{20.0}
        & \textbf{21.0}
        & 19.0
        & \textbf{84.0}
        & \textbf{64.0}
        & \textbf{94.0}
        & \textbf{55.0}
        & 61.0
        & \textbf{59.9} \\
      \midrule

      \rowcolor{oursblue!9}
      \multicolumn{12}{@{}l}{\textit{All-View Recurring Blackout $(B=2, P=6)$}} \\
      \quad X-WAM~\cite{guo2026unified}
        & 98.0
        & 78.0
        & 4.0
        & 18.0
        & \textbf{44.0}
        & 84.0
        & 37.0
        & 57.0
        & 42.0
        & \textbf{70.0}
        & 53.2 \\
      \rowcolor{oursblue!15}
      \quad \textbf{\method{} (Ours)}
        & \textbf{100.0}
        & \textbf{95.0}
        & \textbf{10.0}
        & \textbf{20.0}
        & 16.0
        & \textbf{85.0}
        & \textbf{57.0}
        & \textbf{79.0}
        & \textbf{55.0}
        & 64.0
        & \textbf{58.1} \\
      \bottomrule
    \end{tabular}%
    }
    \vspace{1mm}
    \caption{\textbf{Per-task breakdown under intermittent observations on RoboTwin~2.0.}
    Unlike the full-scale models in Tables~1 and~\ref{tab:robotwin-full}, all models here are trained on the clean-only subset ($5{,}000$ trajectories) for controlled interruption stress-testing. Success rates (\%) are evaluated over $100$ trials per task and averaged across ten tasks. $L$ denotes the duration of a single all-view blackout in decision steps; for recurring blackouts, all visual observations are disabled for $B=2$ consecutive decision steps every $P=6$ decision steps.}
    \label{tab:intermittent_per_task}
  \end{table*}
  

\ptitle{Per-Task Results under All-View Blackouts.}
Table~\ref{tab:intermittent_per_task} reports success rates on ten RoboTwin~2.0 tasks under uninterrupted observations, single all-view blackouts ($L\in\{1,2,4\}$), and recurring all-view blackouts ($B=2$, $P=6$).
\method{} matches or exceeds X-WAM~\cite{guo2026unified} on $8$--$9$ of the ten tasks in each blackout setting.
Its average lead increases from $1.0$~pp under uninterrupted observations ($74.9\%$ vs.\ $73.9\%$) to $12.3$~pp at $L=4$ ($59.9\%$ vs.\ $47.6\%$).
At $L=4$, the largest gains occur on \emph{Scan Object} ($+30.0$~pp) and \emph{Stamp Seal} ($+28.0$~pp), followed by a $13.0$~pp gain on \emph{Hanging Mug}.
On \emph{Stamp Seal}, the two methods switch rank: \method{} trails X-WAM by $4.0$~pp under uninterrupted observations but achieves $55.0\%$ versus $27.0\%$ at $L=4$.
Under recurring blackouts, \method{} gains $22.0$~pp on \emph{Stack Blocks Two} and $17.0$~pp on \emph{Grab Roller}.
The largest deficit occurs on \emph{Open Microwave} ($16.0\%$ vs.\ $44.0\%$), where the gap widens from just $1.0$~pp under uninterrupted observations to $28.0$~pp under recurring blackouts.

\begin{table*}[t]
  \centering
  \footnotesize
  \setlength{\tabcolsep}{17pt}
  \resizebox{\textwidth}{!}{%
  \begin{tabular}{@{}lcccccc@{}}
      \toprule
      \multirow{2}{*}{Method}
        & \multirow{2}{*}{\makecell[c]{World\\Tokens}}
        & \multicolumn{3}{c}{Per-Decision Latency (ms) $\downarrow$}
        & \multirow{2}{*}{\makecell[c]{Freq.\\(Hz) $\uparrow$}}
        & \multirow{2}{*}{\makecell[c]{Peak GPU\\Mem. (GB) $\downarrow$}} \\
      \cmidrule(lr){3-5}
        & & Memory Update & DiT Forward & Total & & \\
      \midrule
      X-WAM~\cite{guo2026unified}
        & N/A & N/A & 924.2 & 1169.1 & 27.37 & 28.14 \\
      \midrule
      \rowcolor{oursblue!14}
      \cellcolor{white}
        & 512  & 428.1 & \textbf{749.0} & 1305.4 & 24.52 & \textbf{23.65} \\
      \multirow{-2}{*}{\textbf{\method{} (Ours)}}
        & 1024 & 422.7 & 994.6 & 1544.1 & 20.73 & 23.66 \\
      \bottomrule
    \end{tabular}%
    }
  \vspace{1mm}
  \caption{\textbf{Inference latency and memory efficiency across world-token budgets.} We report per-decision memory-update, DiT forward, and end-to-end total latency (ms), effective control frequency (Hz), and peak GPU memory footprint (GB) compared with X-WAM~\cite{guo2026unified}.}
  \label{tab:app_runtime}
\end{table*}

\subsection{Qualitative Results}
  \label{app:qualitative}

\begin{figure*}[t]
    \centering{\includegraphics[width=\textwidth]{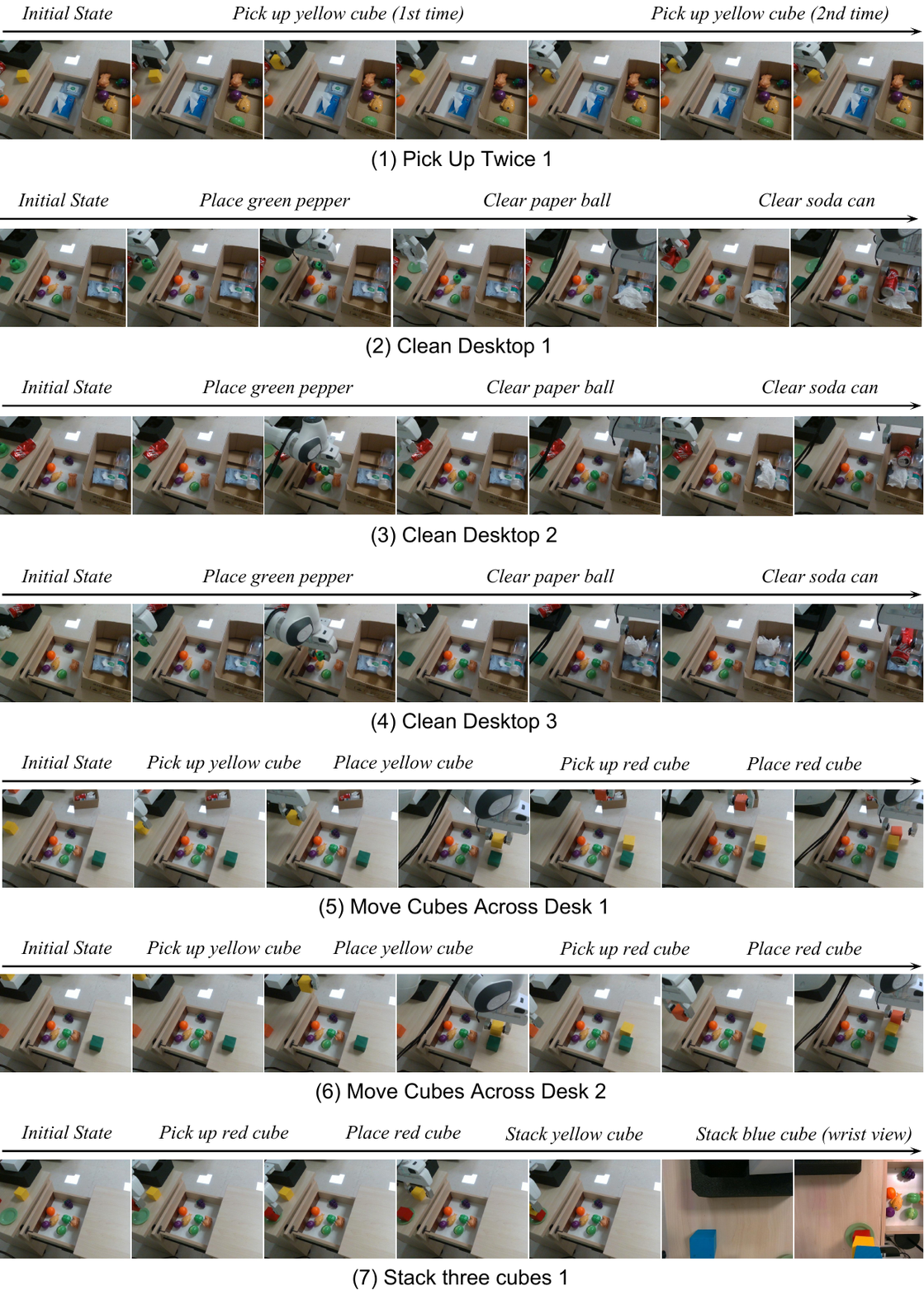}}  
    \caption{
    Qualitative results of \method{} on real-world long-horizon tasks.
    }
    \vspace{1mm}
    \label{fig:qr_2}
\end{figure*}

\begin{figure*}[t]
    \centering{\includegraphics[width=1.0\textwidth]{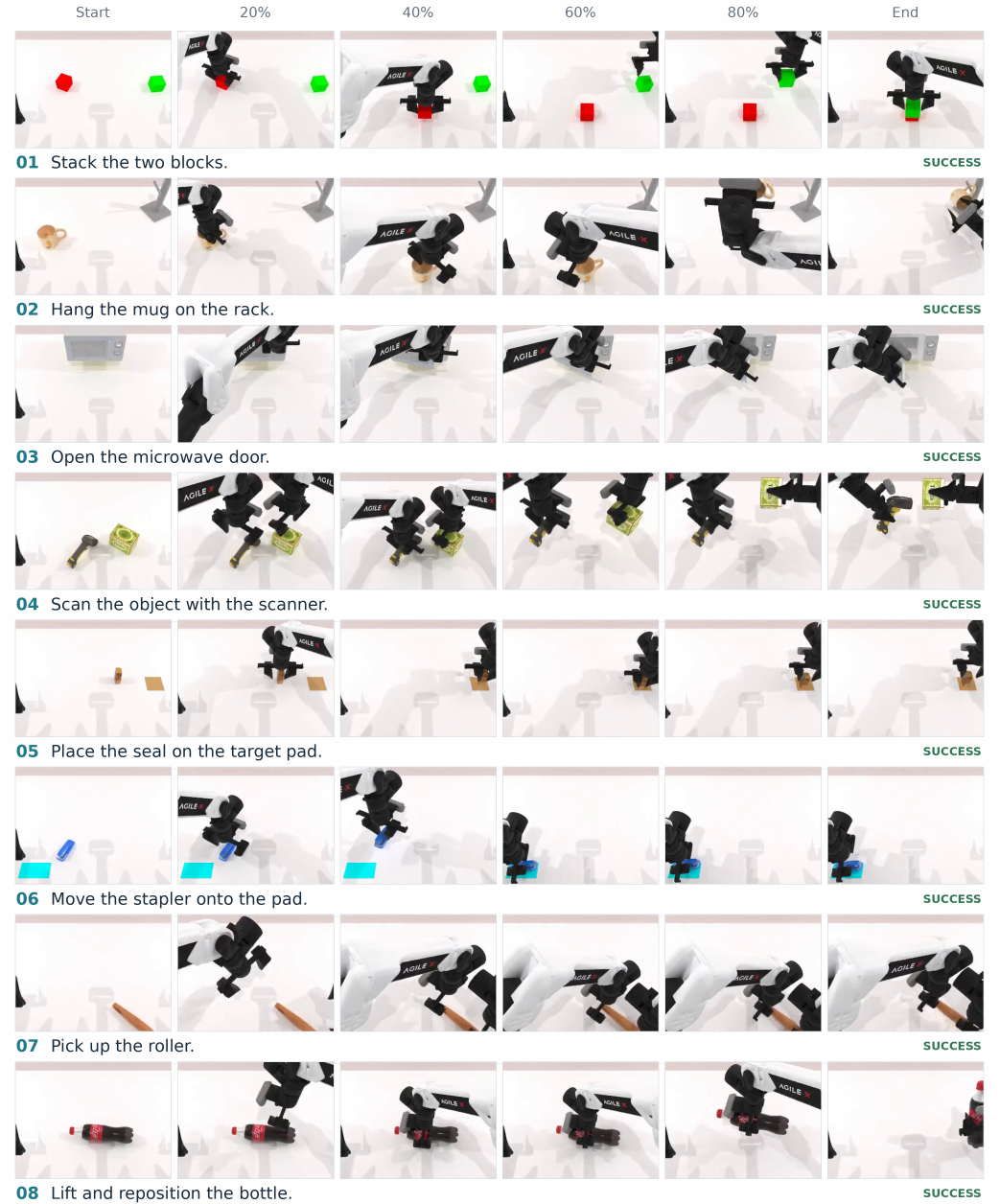}}  
    \caption{
    Qualitative results of \method{} on RoboTwin 2.0.
    }
    \label{fig:qr_3}
\end{figure*}

\begin{figure*}[t]
    \centering{\includegraphics[width=1.0\textwidth]{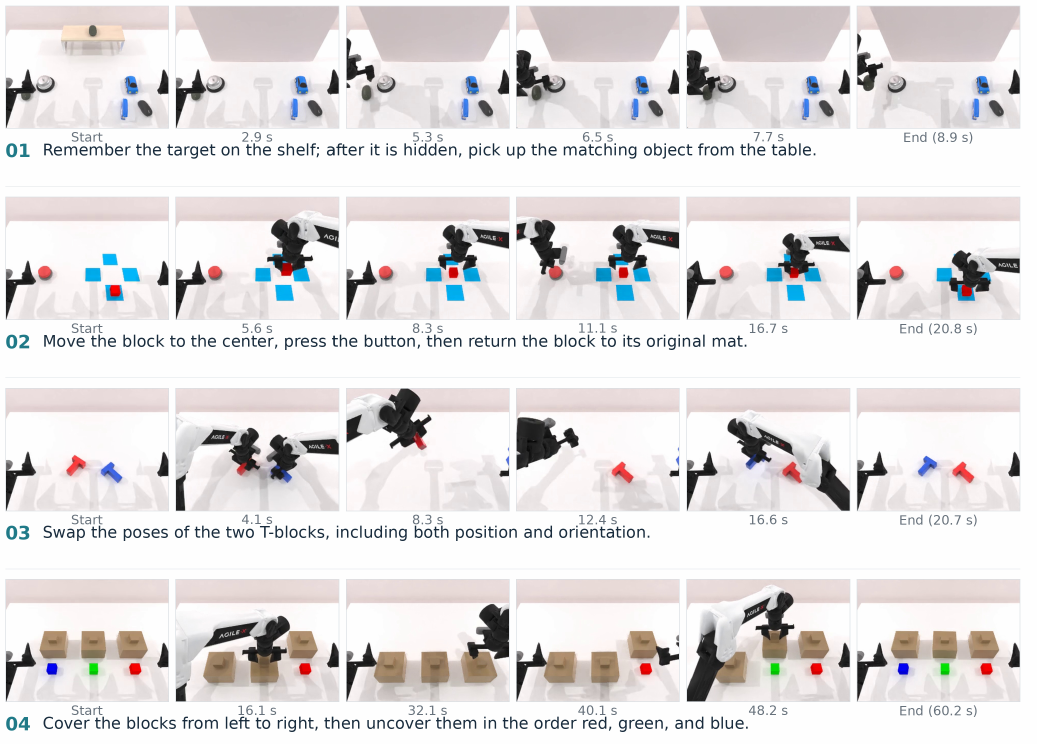}}  
    \caption{
    Qualitative results of \method{} on RMBench.
    }
    \vspace{1mm}
    \label{fig:qr_4}
\end{figure*}

To complement the quantitative evaluations in Sec.~4, Figs.~\ref{fig:qr_2}--\ref{fig:qr_4} present additional rollout visualizations of \method{} across all three benchmarks. Specifically, Fig.~\ref{fig:qr_2} illustrates real-world long-horizon executions, where persistent spatial and episodic state conditioning enables \method{} to track completed sub-goals, handle large viewpoint shifts, and recover targets after temporary out-of-view intervals. Fig.~\ref{fig:qr_3} showcases diverse bimanual trajectories on RoboTwin~2.0, demonstrating precise 3D spatial alignment and smooth contact-rich manipulation across varied scene layouts. Finally, Fig.~\ref{fig:qr_4} depicts rollouts on RMBench, highlighting how compact historical snapshots disambiguate visually indistinguishable states to support memory-dependent reasoning.

\subsection{Runtime Analysis}
\label{Runtime}

Table~\ref{tab:app_runtime} profiles the inference latency and peak GPU memory footprint of \method{} against X-WAM~\cite{guo2026unified}. Because the auxiliary world state decoder is omitted at deployment, \method{} introduces no decoder overhead and achieves a substantially lower peak GPU memory footprint than X-WAM ($23.65$~GB vs.\ $28.14$~GB, a $16.0\%$ reduction). With $512$ world tokens, \method{} runs DiT forward $19.0\%$ faster than X-WAM ($749.0$~ms vs.\ $924.2$~ms); accounting for the $428.1$~ms persistent memory update, end-to-end per-decision latency increases by only $11.7\%$ ($1305.4$~ms vs.\ $1169.1$~ms), sustaining real-time execution at $24.52$~Hz (vs.\ $27.37$~Hz). Scaling the budget from $512$ to $1024$ tokens leaves both memory-update latency ($422.7$~ms) and peak VRAM ($23.66$~GB) virtually unchanged, with the additional $238.7$~ms total latency arising primarily from DiT forward attention ($994.6$~ms) while still maintaining $20.73$~Hz control. Overall, $512$ world tokens offers the best accuracy--efficiency trade-off for real-world deployment.

\subsection{Additional Ablation Studies}
\label{sec:app_ablations}

To complement the component-level ablations in Sec.~4.6, we further dissect the internal design choices of State Evolution, State Retention, State-to-World Prediction, and metric depth sensitivity. To keep exhaustive multi-variant evaluation tractable, all RoboTwin~2.0 ablation variants follow the identical training schedule as Table~5 and are evaluated over $100$ rollouts per task on the ten representative tasks from Table~\ref{tab:intermittent_per_task} under both \emph{Clean} and \emph{Random} settings. For State Retention, which specifically targets extended temporal dependencies, we evaluate directly on our real-world long-horizon suite ($50$ trials per task) and the  RMBench benchmark ($100$ rollouts per task).

\ptitle{Design Choices in State Evolution.}
Table~\ref{tab:app_ablation_evolution} ablates the core spatial mechanisms of Geometry-Grounded State Updating (Sec.~3.2). Removing visibility-guided revision ($P_q \equiv 0$) lowers success by $1.1$/$0.7$~pp under \emph{Clean}/\emph{Random} ($73.8\%$/$72.5\%$ vs.\ $74.9\%$/$73.2\%$), as stale geometry from displaced objects persists and conflicts with new observations. Replacing exponential moving average (EMA) fusion with hard overwriting ($\alpha = 0$) causes a larger drop of $1.9$/$1.3$~pp ($73.0\%$/$71.9\%$), underscoring the value of temporal smoothing against noisy single-frame depth. Omitting the 3D positional encoding $e(x_q)$ degrades performance by $1.3$/$0.7$~pp by weakening explicit world-frame anchoring. Finally, varying the voxel size $\delta$ shows that coarsening the grid ($2\delta$) severely blurs fine contact geometry ($-2.5$/$-1.9$~pp), whereas halving the voxel size ($\delta / 2$) yields only a marginal $+0.2$~pp gain under \emph{Clean} ($75.1\%$) while slightly underperforming under \emph{Random} ($72.9\%$ vs.\ $73.2\%$) due to increased voxel sparsity and higher memory cost. The default resolution $\delta$ thus provides the best accuracy--robustness trade-off.

\begin{table}[t]
  \centering
  \footnotesize
  \setlength{\tabcolsep}{3pt}

  \begin{minipage}[t]{0.47\linewidth}
    \vspace{0pt}
    \centering
    \begin{tabularx}{\linewidth}{@{}>{\raggedright\arraybackslash}Xcc@{}}
      \toprule
      State Evolution Variant & Clean (\%) & Random (\%) \\
      \midrule
      W/o visibility-guided revision ($P_q \equiv 0$)
        & 73.8 & 72.5 \\
      Hard overwrite / no EMA fusion ($\alpha = 0$)
        & 73.0 & 71.9 \\
      W/o 3D position encoding $e(x_q)$
        & 73.6 & 72.5 \\
      Coarser voxel grid ($2\delta$)
        & 72.4 & 71.3 \\
      Finer voxel grid ($\delta / 2$)
        & \textbf{75.1} & \underline{72.9} \\
      \midrule
      \rowcolor{oursblue!14}
      \textbf{Full \method{} (default)}
        & \underline{74.9} & \textbf{73.2} \\
      \bottomrule
    \end{tabularx}\par
    \vspace{1mm}
    \caption{\textbf{Ablation on State Evolution mechanisms on the
      10 RoboTwin~2.0 tasks.} We evaluate visibility-guided pruning,
      temporal EMA fusion ($\alpha$), 3D positional encoding $e(x_q)$,
      and voxel resolution $\delta$. Bold and underlined values denote
      the best and second-best results, respectively.}
    \label{tab:app_ablation_evolution}
  \end{minipage}\hfill%
  \begin{minipage}[t]{0.5\linewidth}
    \vspace{0pt}
    \centering
    \begin{tabularx}{\linewidth}{@{}>{\raggedright\arraybackslash}Xcc@{}}
      \toprule
      State Retention Variant
        & \shortstack{Real-World\\(\%)}
        & \shortstack{RMBench\\(\%)} \\
      \midrule
      Recent snapshots only ($K_h = 0$)
        & 44.0 & 51.4 \\
      Key snapshots only ($K_r = 0$)
        & 52.0 & 59.8 \\
      Uniform subsampling (replacing FPS)
        & 48.0 & 48.6 \\
      \midrule
      \rowcolor{oursblue!14}
      \textbf{Full \method{} (Local--Global FPS)}
        & \textbf{68.5} & \textbf{74.1} \\
      \bottomrule
    \end{tabularx}\par
    \vspace{1mm}
    \caption{\textbf{Ablation on Local--Global State Recalling on
      real-world long-horizon tasks and RMBench.} We report overall
      average success rates (\%).}
    \label{tab:app_ablation_retention}
  \end{minipage}
\end{table}

\ptitle{Design Choices in Local--Global State Recalling.}
Table~\ref{tab:app_ablation_retention} isolates the dual-timescale design and farthest-point sampling (FPS) strategy of State Retention (Sec.~3.3) on long-horizon, memory-critical tasks. Restricting episodic memory to recent snapshots only ($K_h = 0$) causes severe degradation on both real-world tasks ($44.0\%$ vs.\ $68.5\%$, $-24.5$~pp) and RMBench ($51.4\%$ vs.\ $74.1\%$, $-22.7$~pp), as early sub-goal milestones are evicted before task completion. Conversely, retaining only key historical snapshots ($K_r = 0$) recovers long-range context over $K_h = 0$ but still trails the full model by $16.5$~pp (real-world) and $14.3$~pp (RMBench) due to the loss of fine-grained local dynamics. Replacing FPS in Eq.~(9) with uniform temporal subsampling drops accuracy by $20.5$~pp on real-world tasks ($48.0\%$) and $25.5$~pp on RMBench ($48.6\%$), confirming that naively allocating memory slots to redundant static intervals dilutes salient state transitions and can even distract attention from recent context.

\ptitle{Foresight Supervision in State-to-World Prediction.}
Table~\ref{tab:app_ablation_world_pred} examines how the training-only world state decoder (Sec.~3.4) shapes persistent state tokens. Omitting $\mathcal{L}_{\text{world}}$ ($\lambda_4 = 0$) drops success to $71.8\%$/$71.1\%$ ($-3.1$/$-2.1$~pp), consistent with the trend observed across all $50$ tasks in Table~5. Restricting supervision to current-frame reconstruction ($\mathcal{T} = \{t\}$) recovers part of this gap ($73.1\%$/$72.5\%$) yet still trails full foresight-guided alignment ($\mathcal{T} = \{t, t+\Delta\}$) by $1.8$/$0.7$~pp, confirming that predicting near-future multi-view latents encourages dynamically predictive world tokens rather than static appearance memorization. Equally important, removing the structured attention mask that isolates $W_t$ from noisy video, proprioception, and action tokens degrades performance to $72.4\%$/$71.3\%$ ($-2.5$/$-1.9$~pp), verifying that preventing target leakage is essential to force the spatial state pathway itself to encode complete 3D context.

\begin{table}[t]
  \centering
  \footnotesize
  \setlength{\tabcolsep}{3pt}

  \begin{minipage}[t]{0.47\linewidth}
    \vspace{0pt}
    \centering
    \begin{tabularx}{\linewidth}{@{}>{\raggedright\arraybackslash}Xcc@{}}
      \toprule
      State-to-World Supervision Variant & Clean (\%) & Random (\%) \\
      \midrule
      W/o world state decoder ($\lambda_4 = 0$)
        & 71.8 & 71.1 \\
      Current-only reconstruction ($\mathcal{T} = \{t\}$)
        & 73.1 & 72.5 \\
      W/o attention isolation (unmasked $W_t$)
        & 72.4 & 71.3 \\
      \midrule
      \rowcolor{oursblue!14}
      \textbf{Full \method{} ($\mathcal{T}=\{t, t+\Delta\}$, isolated)}
        & \textbf{74.9} & \textbf{73.2} \\
      \bottomrule
    \end{tabularx}\par
    \vspace{1mm}
    \caption{\textbf{Ablation on State-to-World Prediction supervision
      on the 10 RoboTwin~2.0 tasks.} Both foresight latent alignment
      ($\mathcal{T}=\{t, t+\Delta\}$) and structured attention isolation
      are critical for grounding world state tokens.}
    \label{tab:app_ablation_world_pred}
  \end{minipage}\hfill%
  \begin{minipage}[t]{0.5\linewidth}
    \vspace{0pt}
    \centering
    \begin{tabularx}{\linewidth}{@{}>{\raggedright\arraybackslash}Xcc@{}}
      \toprule
      Depth Input Source & Clean (\%) & Random (\%) \\
      \midrule
      Ground-truth simulator depth
        & \textbf{76.1} & \textbf{74.6} \\
      \rowcolor{oursblue!14}
      \textbf{Estimated depth (Depth Anything~3, default)}
        & 74.9 & 73.2 \\
      Estimated depth + Gaussian noise ($\sigma = 2\text{ cm}$)
        & 74.2 & 72.4 \\
      \bottomrule
    \end{tabularx}\par
    \vspace{1mm}
    \caption{\textbf{Sensitivity to depth source and geometric noise
      on the 10 RoboTwin~2.0 tasks.} We compare ground-truth depth,
      fine-tuned Depth Anything~3 predictions (default), and
      synthetically perturbed depth inputs.}
    \label{tab:app_ablation_depth}
  \end{minipage}
\end{table}

\ptitle{Sensitivity to Metric Depth Estimation.}
Finally, Table~\ref{tab:app_ablation_depth} evaluates how 3D lifting responds to depth quality. Replacing fine-tuned Depth Anything~3 predictions with ground-truth simulator depth improves success by $1.2$/$1.4$~pp ($76.1\%$/$74.6\%$), indicating that estimated metric depth already captures most of the geometric benefit required for voxel-grounded state updates while leaving modest headroom for stronger depth estimators. Conversely, injecting zero-mean Gaussian noise ($\sigma = 2\text{ cm}$) into estimated depth reduces success by only $0.7$/$0.8$~pp ($74.2\%$/$72.4\%$). This graceful degradation stems from voxel-level feature aggregation, EMA temporal smoothing, and the free-space safety margin $\epsilon$ in Eq.~(5), which jointly buffer the persistent spatial bank against moderate depth perturbations.

\section{Limitations and Future Work}
\label{sec:app_limitations}

While explicit 3D grounding enables strong robustness under partial observability and visual interruptions, \method{} currently relies on estimated metric depth and calibrated camera extrinsics to lift multi-view features into a shared world frame; although Table~\ref{tab:app_ablation_depth} demonstrates resilience to moderate depth noise, extreme depth artifacts or calibration drift can still affect spatial alignment. In addition, maintaining an explicit workspace-bounded 3D voxel bank $\mathcal{M}_t$ ties spatial coverage to a fixed grid resolution, which introduces modest update overhead and constrains deployment in unbounded or mobile manipulation settings. In future work, we plan to explore pose-free, more flexible world-state representations (e.g., self-supervised implicit or geometry-adaptive memories) that evolve directly from uncalibrated RGB streams without requiring explicit camera extrinsics or fixed 3D voxel grids.

\begin{table*}[p]
  \setlength{\abovecaptionskip}{6pt}
  \setlength{\belowcaptionskip}{0pt}
  \centering
  \footnotesize
  \setlength{\tabcolsep}{3pt}
  \renewcommand{\arraystretch}{1.22}
  \begin{adjustbox}{width=\textwidth,max totalheight=0.92\textheight,keepaspectratio,center}
  \begin{tabular}{>{\centering\arraybackslash}m{3.4cm} *{16}{c}}
    \toprule
    \textbf{\makecell[c]{Simulation Task}}
      & \multicolumn{2}{c}{$\mathbf{\pi}_{\mathbf{0.5}}$}
      & \multicolumn{2}{c}{\textbf{X-VLA}}
      & \multicolumn{2}{c}{\textbf{Motus}}
      & \multicolumn{2}{c}{\makecell[c]{\textbf{GigaWorld}\\\textbf{Policy}}}
      & \multicolumn{2}{c}{\textbf{X-WAM}}
      & \multicolumn{2}{c}{\textbf{Fast-WAM}}
      & \multicolumn{2}{c}{\makecell[c]{\textbf{FlowWAM}\\\textbf{w/ PT}}}
      & \multicolumn{2}{c}{\textbf{StateWAM}} \\
      & \textbf{\emph{Clean}} & \textbf{\emph{Rand.}} & \textbf{\emph{Clean}} & \textbf{\emph{Rand.}} & \textbf{\emph{Clean}} & \textbf{\emph{Rand.}} & \textbf{\emph{Clean}} & \textbf{\emph{Rand.}} & \textbf{\emph{Clean}} & \textbf{\emph{Rand.}} & \textbf{\emph{Clean}} & \textbf{\emph{Rand.}} & \textbf{\emph{Clean}} & \textbf{\emph{Rand.}} & \textbf{\emph{Clean}} & \textbf{\emph{Rand.}} \\
    \midrule
\textit{Adjust Bottle} & 79\% & 83\% & \textbf{100\%} & 99\% & 89\% & 93\% & \textbf{100\%} & \textbf{100\%} & \textbf{100\%} & 99\% & \textbf{100\%} & \textbf{100\%} & 99\% & \textbf{100\%} & \textbf{100\%} & \textbf{100\%} \\
\textit{Beat Block Hammer} & 63\% & 50\% & 92\% & 88\% & 95\% & 88\% & 86\% & 86\% & 98\% & 96\% & \textbf{99\%} & 97\% & \textbf{99\%} & \textbf{100\%} & \textbf{99\%} & \textbf{100\%} \\
\textit{Blocks Ranking Rgb} & 43\% & 35\% & 83\% & 83\% & 99\% & 97\% & 92\% & 96\% & 99\% & 95\% & \textbf{100\%} & \textbf{100\%} & 99\% & \textbf{100\%} & 99\% & 98\% \\
\textit{Blocks Ranking Size} & 8\% & 14\% & 67\% & 74\% & 75\% & 63\% & 44\% & 48\% & 76\% & 82\% & \textbf{94\%} & \textbf{98\%} & 82\% & 94\% & 85\% & 94\% \\
\textit{Click Alarmclock} & 97\% & 93\% & 99\% & 99\% & \textbf{100\%} & \textbf{100\%} & \textbf{100\%} & \textbf{100\%} & 98\% & 99\% & \textbf{100\%} & \textbf{100\%} & 98\% & \textbf{100\%} & 99\% & \textbf{100\%} \\
\textit{Click Bell} & 75\% & 76\% & \textbf{100\%} & \textbf{100\%} & \textbf{100\%} & \textbf{100\%} & \textbf{100\%} & \textbf{100\%} & \textbf{100\%} & \textbf{100\%} & \textbf{100\%} & \textbf{100\%} & 95\% & 85\% & 97\% & 93\% \\
\textit{Dump Bin Bigbin} & 30\% & 42\% & 79\% & 77\% & 95\% & 91\% & 92\% & \textbf{100\%} & 90\% & 96\% & \textbf{97\%} & 96\% & 96\% & 98\% & 96\% & 97\% \\
\textit{Grab Roller} & 90\% & 89\% & \textbf{100\%} & \textbf{100\%} & \textbf{100\%} & \textbf{100\%} & \textbf{100\%} & \textbf{100\%} & \textbf{100\%} & \textbf{100\%} & \textbf{100\%} & \textbf{100\%} & \textbf{100\%} & 99\% & \textbf{100\%} & \textbf{100\%} \\
\textit{Handover Block} & 18\% & 19\% & 73\% & 37\% & 86\% & 73\% & 80\% & 80\% & 88\% & 79\% & 95\% & \textbf{81\%} & \textbf{96\%} & 78\% & 95\% & \textbf{81\%} \\
\textit{Handover Mic} & 28\% & 18\% & 0\% & 0\% & 78\% & 63\% & 72\% & 72\% & 88\% & 89\% & 99\% & \textbf{100\%} & 99\% & 99\% & \textbf{100\%} & \textbf{100\%} \\
\textit{Hanging Mug} & 3\% & 3\% & 23\% & 27\% & 38\% & 38\% & 16\% & 12\% & 46\% & 55\% & 58\% & 62\% & 65\% & 68\% & \textbf{68\%} & \textbf{71\%} \\
\textit{Lift Pot} & 0\% & 0\% & 99\% & \textbf{100\%} & 96\% & 99\% & 98\% & 98\% & \textbf{100\%} & 99\% & \textbf{100\%} & \textbf{100\%} & 98\% & \textbf{100\%} & \textbf{100\%} & \textbf{100\%} \\
\textit{Move Can Pot} & 29\% & 27\% & 89\% & 86\% & 34\% & 74\% & 76\% & 78\% & 80\% & 84\% & 90\% & 88\% & 96\% & 97\% & \textbf{97\%} & \textbf{98\%} \\
\textit{Move Pillbottle Pad} & 33\% & 29\% & 73\% & 71\% & 93\% & 96\% & 90\% & 90\% & 96\% & 98\% & \textbf{100\%} & \textbf{99\%} & \textbf{100\%} & 98\% & \textbf{100\%} & \textbf{99\%} \\
\textit{Move Playingcard Away} & 59\% & 67\% & 93\% & 98\% & \textbf{100\%} & 96\% & 78\% & 72\% & \textbf{100\%} & 98\% & \textbf{100\%} & \textbf{100\%} & \textbf{100\%} & 99\% & \textbf{100\%} & \textbf{100\%} \\
\textit{Move Stapler Pad} & 16\% & 18\% & 78\% & 73\% & 83\% & \textbf{85\%} & \textbf{92\%} & 82\% & 67\% & 70\% & 77\% & 64\% & 89\% & 83\% & 88\% & 82\% \\
\textit{Open Laptop} & 19\% & 35\% & 93\% & \textbf{100\%} & 95\% & 91\% & 96\% & 98\% & 96\% & 97\% & 98\% & \textbf{100\%} & \textbf{99\%} & 99\% & \textbf{99\%} & \textbf{100\%} \\
\textit{Open Microwave} & 35\% & 37\% & 79\% & 71\% & \textbf{95\%} & 91\% & 74\% & 66\% & 89\% & \textbf{92\%} & 62\% & 45\% & 67\% & 72\% & 71\% & 74\% \\
\textit{Pick Diverse Bottles} & 5\% & 3\% & 58\% & 36\% & 90\% & 91\% & 82\% & 70\% & 91\% & 92\% & 80\% & 85\% & 90\% & 91\% & \textbf{92\%} & \textbf{93\%} \\
\textit{Pick Dual Bottles} & 10\% & 6\% & 47\% & 36\% & 96\% & 90\% & 86\% & 86\% & 99\% & \textbf{100\%} & \textbf{100\%} & 96\% & \textbf{100\%} & 99\% & \textbf{100\%} & \textbf{100\%} \\
\textit{Place A2b Left} & 62\% & 60\% & 48\% & 49\% & 88\% & 79\% & 94\% & 88\% & 90\% & 87\% & \textbf{95\%} & \textbf{93\%} & 94\% & \textbf{93\%} & \textbf{95\%} & \textbf{93\%} \\
\textit{Place A2b Right} & 62\% & 57\% & 36\% & 36\% & 91\% & 87\% & 90\% & 92\% & 92\% & 89\% & 93\% & \textbf{99\%} & \textbf{99\%} & 96\% & \textbf{99\%} & 98\% \\
\textit{Place Bread Basket} & 48\% & 56\% & 81\% & 71\% & 91\% & 94\% & 82\% & 82\% & 90\% & 91\% & 91\% & 93\% & \textbf{96\%} & \textbf{97\%} & 93\% & 95\% \\
\textit{Place Bread Skillet} & 38\% & 46\% & 77\% & 67\% & 86\% & 83\% & \textbf{94\%} & 90\% & 90\% & \textbf{96\%} & 90\% & 93\% & 93\% & 89\% & 92\% & 91\% \\
\textit{Place Burger Fries} & 66\% & 70\% & 94\% & 94\% & 98\% & 98\% & 98\% & 96\% & 97\% & 99\% & 96\% & 99\% & \textbf{99\%} & 99\% & \textbf{99\%} & \textbf{100\%} \\
\textit{Place Can Basket} & 19\% & 25\% & 49\% & 52\% & 81\% & 76\% & 78\% & 74\% & \textbf{84\%} & \textbf{82\%} & 71\% & 69\% & 63\% & 56\% & 66\% & 61\% \\
\textit{Place Cans Plasticbox} & 40\% & 47\% & 97\% & 98\% & 98\% & 94\% & \textbf{100\%} & \textbf{100\%} & 99\% & 98\% & 99\% & 96\% & 99\% & 96\% & 99\% & 96\% \\
\textit{Place Container Plate} & 71\% & 78\% & 97\% & 95\% & \textbf{98\%} & 99\% & \textbf{98\%} & 96\% & \textbf{98\%} & \textbf{100\%} & 96\% & \textbf{100\%} & \textbf{98\%} & 98\% & \textbf{98\%} & \textbf{100\%} \\
\textit{Place Dual Shoes} & 12\% & 7\% & 79\% & \textbf{88\%} & 93\% & 87\% & \textbf{96\%} & 84\% & 83\% & 81\% & 94\% & \textbf{88\%} & 82\% & 77\% & 84\% & 80\% \\
\textit{Place Empty Cup} & 75\% & 86\% & \textbf{100\%} & 98\% & 99\% & 98\% & 90\% & 90\% & 98\% & 99\% & \textbf{100\%} & \textbf{100\%} & \textbf{100\%} & \textbf{100\%} & \textbf{100\%} & \textbf{100\%} \\
\textit{Place Fan} & 25\% & 36\% & 80\% & 75\% & 91\% & 87\% & 92\% & 94\% & 84\% & 92\% & \textbf{96\%} & \textbf{96\%} & 94\% & 94\% & 94\% & 94\% \\
\textit{Place Mouse Pad} & 21\% & 26\% & 70\% & 70\% & 66\% & 68\% & 88\% & 90\% & 84\% & 86\% & 83\% & 89\% & 96\% & 94\% & \textbf{97\%} & \textbf{96\%} \\
\textit{Place Object Basket} & 43\% & 36\% & 44\% & 39\% & 81\% & 87\% & \textbf{90\%} & \textbf{92\%} & 85\% & 87\% & 89\% & 88\% & 82\% & 83\% & 85\% & 84\% \\
\textit{Place Object Scale} & 40\% & 49\% & 52\% & 74\% & 88\% & 85\% & 88\% & 80\% & 93\% & 89\% & 90\% & \textbf{97\%} & \textbf{95\%} & 93\% & \textbf{95\%} & 93\% \\
\textit{Place Object Stand} & 74\% & 65\% & 86\% & 88\% & 98\% & 97\% & \textbf{100\%} & \textbf{98\%} & 97\% & 96\% & 90\% & 94\% & 90\% & 94\% & 92\% & 94\% \\
\textit{Place Phone Stand} & 49\% & 53\% & 88\% & 87\% & 87\% & 86\% & 82\% & 72\% & 75\% & 80\% & \textbf{97\%} & \textbf{99\%} & 96\% & 96\% & 95\% & 97\% \\
\textit{Place Shoe} & 57\% & 61\% & 96\% & 95\% & \textbf{99\%} & 97\% & 98\% & 96\% & 97\% & 99\% & 96\% & 99\% & \textbf{99\%} & \textbf{100\%} & \textbf{99\%} & 99\% \\
\textit{Press Stapler} & 80\% & 70\% & 92\% & \textbf{98\%} & 93\% & \textbf{98\%} & \textbf{96\%} & 96\% & 94\% & 90\% & 90\% & 97\% & 88\% & 90\% & 90\% & 92\% \\
\textit{Put Bottles Dustbin} & 12\% & 9\% & 74\% & 77\% & 81\% & 79\% & 72\% & 70\% & 85\% & 95\% & 95\% & 90\% & 96\% & 94\% & \textbf{97\%} & \textbf{96\%} \\
\textit{Put Object Cabinet} & 24\% & 15\% & 46\% & 48\% & 88\% & 71\% & 74\% & 74\% & 66\% & 76\% & \textbf{94\%} & \textbf{89\%} & 92\% & 86\% & 92\% & 87\% \\
\textit{Rotate Qrcode} & 47\% & 56\% & 34\% & 33\% & 89\% & 73\% & 90\% & 84\% & 84\% & 83\% & \textbf{93\%} & 89\% & 88\% & \textbf{91\%} & 90\% & \textbf{91\%} \\
\textit{Scan Object} & 42\% & 38\% & 14\% & 36\% & 67\% & 66\% & 60\% & 64\% & 86\% & 79\% & 89\% & 92\% & 92\% & 94\% & \textbf{94\%} & \textbf{95\%} \\
\textit{Shake Bottle Horizontally} & 96\% & \textbf{100\%} & \textbf{100\%} & \textbf{100\%} & \textbf{100\%} & 98\% & \textbf{100\%} & 98\% & \textbf{100\%} & 99\% & \textbf{100\%} & \textbf{100\%} & 98\% & 97\% & 99\% & 98\% \\
\textit{Shake Bottle} & 91\% & \textbf{100\%} & 99\% & \textbf{100\%} & \textbf{100\%} & 97\% & \textbf{100\%} & \textbf{100\%} & 99\% & 99\% & \textbf{100\%} & \textbf{100\%} & 99\% & 97\% & 99\% & 98\% \\
\textit{Stack Blocks Three} & 15\% & 16\% & 6\% & 10\% & 91\% & 95\% & 70\% & 78\% & 97\% & 95\% & 95\% & \textbf{97\%} & \textbf{99\%} & 95\% & 97\% & 95\% \\
\textit{Stack Blocks Two} & 48\% & 56\% & 92\% & 87\% & \textbf{100\%} & 98\% & \textbf{100\%} & 94\% & \textbf{100\%} & \textbf{100\%} & \textbf{100\%} & \textbf{100\%} & \textbf{100\%} & \textbf{100\%} & \textbf{100\%} & \textbf{100\%} \\
\textit{Stack Bowls Three} & 33\% & 35\% & 76\% & 86\% & 79\% & \textbf{87\%} & 70\% & 72\% & \textbf{88\%} & 82\% & 80\% & 81\% & 81\% & 83\% & 82\% & 84\% \\
\textit{Stack Bowls Two} & 78\% & 66\% & 96\% & 93\% & \textbf{98\%} & \textbf{98\%} & 96\% & 92\% & \textbf{98\%} & \textbf{98\%} & 92\% & \textbf{98\%} & 95\% & 95\% & \textbf{98\%} & 97\% \\
\textit{Stamp Seal} & 36\% & 23\% & 76\% & 82\% & 93\% & 92\% & \textbf{96\%} & \textbf{98\%} & 93\% & 95\% & 90\% & 94\% & 94\% & 96\% & 94\% & 95\% \\
\textit{Turn Switch} & 5\% & 6\% & 40\% & 61\% & \textbf{84\%} & 78\% & 82\% & \textbf{84\%} & 61\% & 72\% & 61\% & 59\% & 83\% & 75\% & 82\% & 77\% \\
\midrule
\textbf{\textit{Overall Average}} & 42.98 & 43.84 & 72.88 & 72.84 & 88.66 & 87.02 & 86.36 & 85.04 & 89.76 & 90.68 & 91.88 & 91.78 & 92.94 & 92.14 & \textbf{93.62} & \textbf{93.12} \\
    \bottomrule
  \end{tabular}
  \end{adjustbox}
  \caption{\textbf{Full RoboTwin 2.0 per-task policy success rates under \emph{Clean} and \emph{Random} scenes.}
  Bold indicates the best reported result for each task and scene setting. PT denotes large-scale pretraining.}
  \label{tab:robotwin-full}
\end{table*}

\end{document}